\documentclass[11pt,a4paper,fleqn]{extarticle}

\usepackage[
    top=20mm,
    bottom=20mm,
    left=18mm,
    right=18mm
]{geometry}

\usepackage{graphicx}
\usepackage{titlesec}
\usepackage{fancyhdr}
\usepackage{array}
\usepackage{booktabs}
\usepackage{tikz}
\usepackage[most]{tcolorbox}
\usepackage{amsmath}
\usepackage{amsfonts}
\usepackage{fontspec}
\usepackage{xcolor}
\usepackage{colortbl}
\usepackage{threeparttable}

\usepackage[numbers,compress]{natbib}
\usepackage{microtype}
\usepackage{subcaption}
\usepackage{multirow}
\usepackage{makecell}
\usepackage{enumitem}
\usepackage{caption}
\usepackage{xurl}
\usepackage{hyperref}
\titlespacing*{\paragraph}{0pt}{0pt}{1em}
\titleformat{\section}
    {\sffamily\large\bfseries}
    {\thesection}
    {1em}
    {}

\titleformat{\subsection}
  {\sffamily\normalsize\bfseries}
  {\thesubsection}
  {1em}
  {}

\titleformat{\subsubsection}
  {\sffamily\normalsize\bfseries}
  {\thesubsubsection}
  {1em}
  {}

\titleformat{\paragraph}[runin]
  {\normalsize\bfseries}
  {\theparagraph}
  {1em}
  {}

\setlist{topsep=0pt, partopsep=0pt, itemsep=2pt, parsep=0pt}

\definecolor{tether-gray}{HTML}{F2F1EF}
\definecolor{tether-link}{HTML}{1A7F64}

\hypersetup{
    colorlinks=true,
    linkcolor=tether-link,
    citecolor=tether-link,
    urlcolor=tether-link
}

\tcbset{tethertable/.style={
    colback=tether-gray,
    colframe=tether-gray,
    boxrule=0pt,
    arc=5pt,
    left=10pt,
    right=10pt,
    top=8pt,
    bottom=8pt,
    before skip=0pt,
    after skip=0pt
}}
\let\tetherorigtable\table
\let\endtetherorigtable\endtable
\renewenvironment{table}[1][tbp]
  {\tetherorigtable[#1tp]\begin{tcolorbox}[tethertable]}
  {\end{tcolorbox}\endtetherorigtable}

\definecolor{lightgraybg}{RGB}{224, 222, 218}
\definecolor{avgcol}{RGB}{232, 240, 247}
\definecolor{avg2col}{RGB}{231, 244, 233}
\newcommand{\gc}[1]{\cellcolor{lightgraybg}#1}
\newcommand{\pmstd}[2]{#1\,{\scriptsize$\pm$\,#2}}

\definecolor{pbarcol}{RGB}{201, 221, 242}
\newlength{\pbw}
\newcommand{\pbar}[2]{\rlap{\textcolor{pbarcol}{\rule[-0.08ex]{#1\pbw}{1.18ex}}}\makebox[\pbw][r]{#2}}

\newcommand{\papertitle}{TranscribePsy-250M: Pareto-Optimal Multilingual Speech Recognition for On-Device Use}

\newcommand{\paperabstract}{%
In this technical report, we introduce TranscribePsy-250M, a family of compact multilingual speech recognition models for on-device use. \textit{TranscribePsy-250M-EU} covers 25 European languages and uses CAFE, a feature distillation method with language-routed adapters. \textit{TranscribePsy-250M-EU-sub} covers the eight languages of Multilingual LibriSpeech (MLS). We also release two on-device builds of each model: an 8-bit (Q8\_0) GGUF model and a 6-bit palettized Core ML model for the Apple Neural Engine (ANE). All models are initialized by structured pruning of Parakeet-TDT-0.6B-v3 and trained by knowledge distillation on 564k hours of speech. TranscribePsy-250M-EU reaches a word error rate (WER) of 8.02 on the 16 English and multilingual test sets of the Open ASR Leaderboard, 6.58 on the MLS test sets of eight languages and 21.56 on the Common Voice v25 test sets of 24 languages, ahead of every model of similar size that we evaluate. TranscribePsy-250M-EU-sub lowers the first two to 7.50 and 5.87, and sets the new Pareto frontier of multilingual WER and model size on the official Open ASR Leaderboard. On six phones, the GGUF builds of both models run at a real-time factor of 0.026 to 0.075 and have lower latency and memory than all six other systems we compare. On the ANE, the Core ML build of TranscribePsy-250M-EU runs up to 403 times faster than real time. Compared with a state-of-the-art Core ML model, {TranscribePsy-250M-EU-sub-coreml} is better on every inference metric we measure. All models are released under the Apache 2.0 license.
}

\newcommand{\huggingfaceurl}{https://huggingface.co/collections/qvac/transcribepsy}
\newcommand{\githuburl}{https://github.com/tether-ai-research/qvac-transcribepsy}

\newcommand{\paperlink}[3]{%
  \href{#2}{\raisebox{-0.2em}{\includegraphics[height=1.15em]{#1}}\hspace{0.4em}\textcolor{black}{\bfseries #3}}%
}

\begin{document}

\begin{flushleft}
\includegraphics[height=13.6pt]{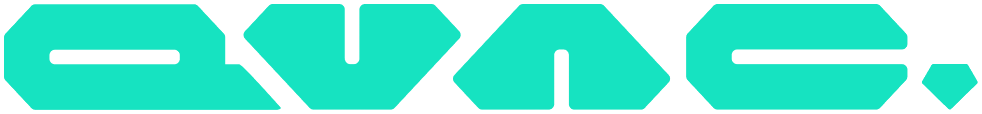}%
\hspace{10pt}{\color[HTML]{9A9A9A}\rule[-2pt]{0.6pt}{24pt}}\hspace{10pt}%
\includegraphics[height=18pt]{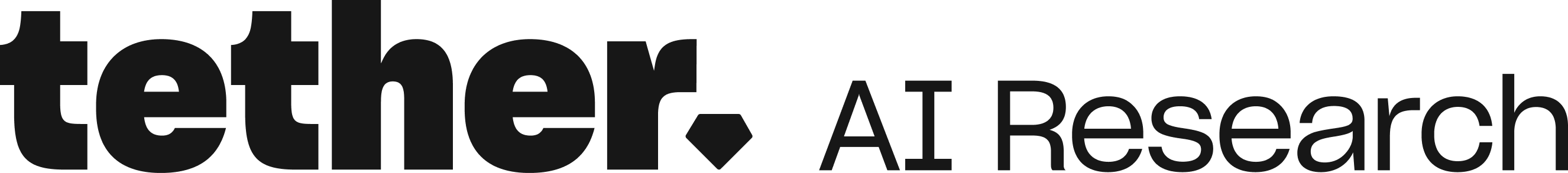}
\end{flushleft}

\vspace{10pt}

\begin{tcolorbox}[
    colback=tether-gray,
    colframe=tether-gray,
    boxrule=0pt,
    arc=5pt,
    left=15pt,
    right=15pt,
    top=15pt,
    bottom=15pt,
    width=\textwidth
]

{\sffamily\fontsize{20.74}{25}\selectfont\bfseries\raggedright\hyphenpenalty=10000
\papertitle
\par}

\vspace{5pt}

{\sffamily\fontsize{11}{13.6}\selectfont\bfseries
Tianchi Liu, Nicholas Moratelli, Mohammadreza Zolfaghari, Khurram Azeem Hashmi, Rishabh Jain, Louis Lu, Chang Dae Park, Pengfei Wei, Amril Nazir
\par}

\vspace{2.5pt}

{\sffamily\fontsize{11}{13.6}\selectfont
Tether Data, S.A. de C.V. d.b.a. Tether AI Research
\par}

\vspace{6pt}

{\fontsize{11}{13.6}\selectfont
\sffamily
\paperlink{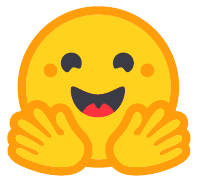}{\huggingfaceurl}{\mdseries\huggingfaceurl}\\[3pt]
\paperlink{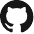}{\githuburl}{\mdseries\githuburl}
\par}

\vspace{15pt}

{\normalsize
\paperabstract
\par}

\end{tcolorbox}

\suppressfloats[t]

\vspace{10pt}

\begin{figure}[h]
    \centering
    \includegraphics[width=0.98\linewidth]{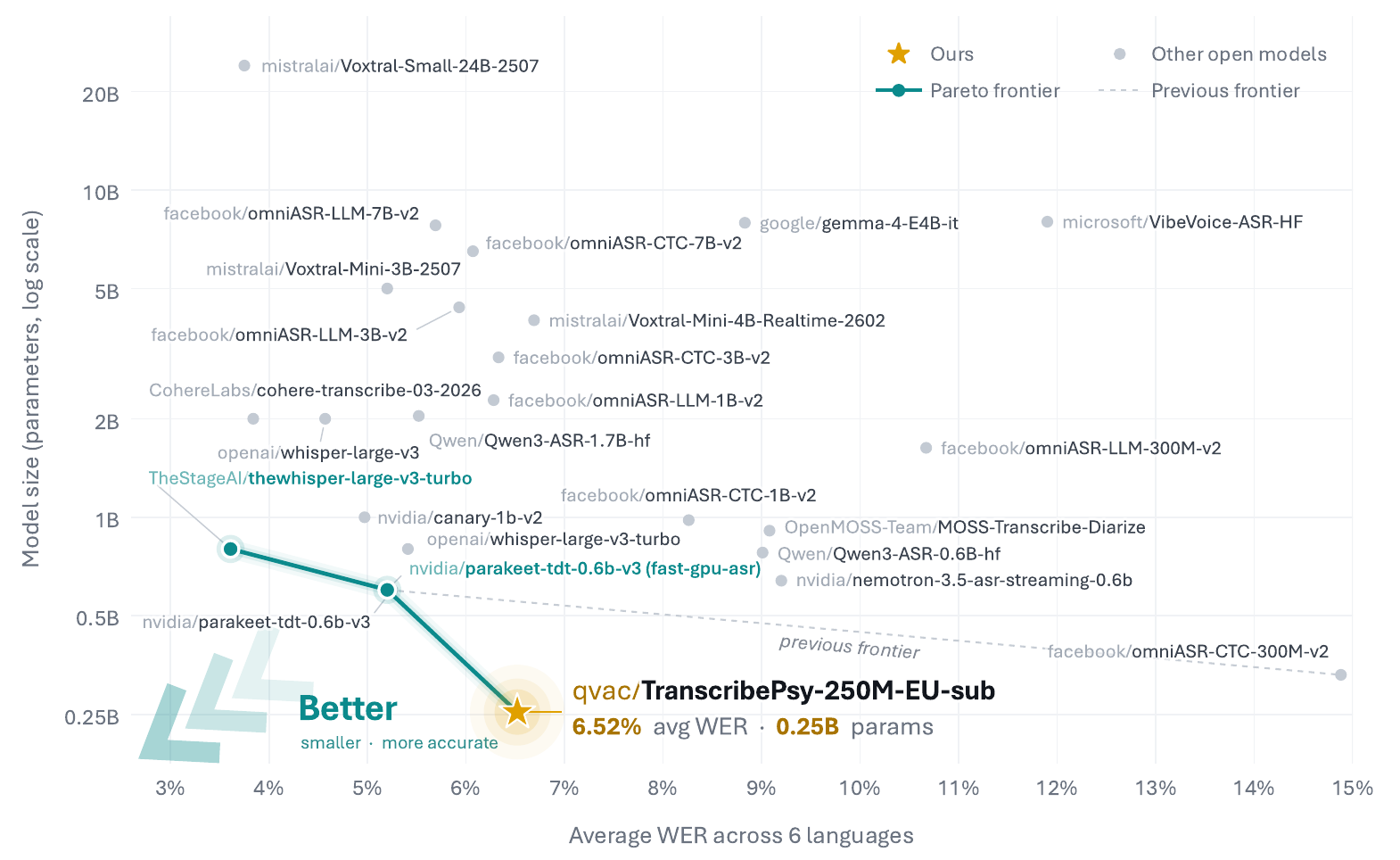}
    \vspace{-3mm}
    \caption{Multilingual WER against model size on the Open ASR Leaderboard~\citep{srivastav2025openasr}. {All data in the plot are taken from the official leaderboard page} (\url{https://huggingface.co/spaces/hf-audio/open_asr_leaderboard}, retrieved on 26 October 2026, leaderboard version 26-10-2026). The x-axis is the average WER (\%) over six languages (German, French, Italian, Spanish, Portuguese and Dutch). TranscribePsy-250M-EU-sub is listed on the official leaderboard from this version.}
    \label{fig:oasr-pareto}
\end{figure}

\section{Introduction}
\label{sec:intro}
Multilingual automatic speech recognition (ASR) has improved quickly with larger models and more training data~\citep{11464449, kuzmenko26_interspeech, ICLR2026_b05c1fb3, 11460439, 11731498}. Whisper~\citep{radford2023whisper} uses an attention-based encoder-decoder, Parakeet-TDT-0.6B-v3~\citep{parakeet} uses a transducer, OWSM~\citep{peng2025owsm} and omniASR~\citep{omnilingualasr2025} cover many languages, and Qwen3-ASR~\citep{qwen3asr} builds on a large language model. These models are designed and evaluated mainly on GPUs.

Many applications, however, need ASR to run on the device~\citep{he2019streaming}. Voice notes, dictation, meeting notes and captions often contain private or sensitive content, such as personal data or business secrets, so the audio should stay on the phone. When the network connection is missing or unstable, on-device processing is the only option. Real-time interaction on devices such as smart glasses and robots also needs low latency, careful use of compute and little upstream bandwidth. In these systems, ASR is often the first step: the agent turns speech into text before it carries out the task, for example with a vision-language model~\citep{hashmi2026visionpsy} or a translation model~\citep{gritta2026translatepsy}, and it may reply with expressive synthesized speech~\citep{liu2026emotra}. On-device ASR is therefore needed both for fully on-device AI and for systems that split complex tasks between the device and the cloud to reduce latency and share the compute~\citep{kang2017neurosurgeon}. Compact models for on-device use are now developed for many tasks, including language models such as SmolLM2~\citep{allal2025smollm2}, vision-language models such as MobileVLM~\citep{chu2023mobilevlm}, SmolVLM~\citep{marafioti2025smolvlm} and VisionPsy-Nano~\citep{hashmi2026visionpsy}, translation models such as TranslatePsy-AfriSLM~\citep{gritta2026translatepsy}, medical language models such as  MedPsy~\citep{vitabile2026medpsy}, and ASR models such as Moonshine~\citep{jeffries2024moonshine}.

A phone has much less memory and compute than a GPU server, and it shares them with other apps. Its neural processing unit, such as the Apple Neural Engine (ANE), can run a model several times faster than its CPU~\citep{nishimura2026iparakeet}, but only with fixed input shapes and in a dedicated format such as Core ML. The small members of the open model families fit on a phone, but they lose much of the accuracy of the larger members. On the eight languages of Multilingual LibriSpeech (MLS), Whisper-small has a word error rate (WER) of 11.51 against 7.76 for Whisper-medium, and omniASR-CTC-300M v2 has 11.89 against 7.71 for omniASR-CTC-1B v2 (Section~\ref{sec:accuracy}).

Knowledge distillation from a strong teacher is a standard way to close this gap~\citep{hinton2015kd,gandhi2023distilwhisper, 11463778}. A multilingual student must also balance English against the other languages~\citep{li-etal-2026-lcma, 11464266, xiao-etal-2026-adapting, dahal2026mixture, shi2026ruby}. In our earlier work on CAFE (Confined-Adapter Feature distilla-
tion)~\citep{liu2026cafe}, feature distillation lowered the WER on non-English languages but raised it on English when it updated the shared encoder. CAFE confines the feature loss to language-routed adapters, which reduces this trade-off.

\begin{figure}[t]
    \centering
    \includegraphics[width=\linewidth]{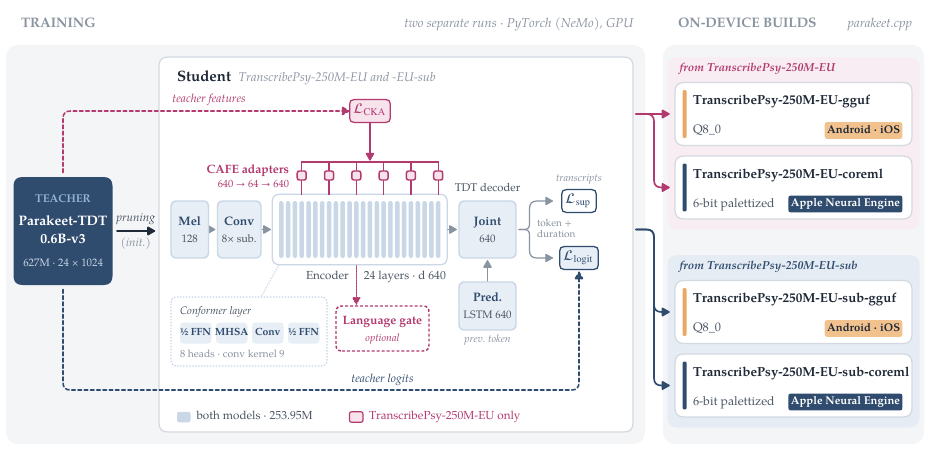}
    \caption{Overview of the TranscribePsy-250M family. TranscribePsy-250M-EU and TranscribePsy-250M-EU-sub are trained in two separate runs. Both start from the structured pruning of Parakeet-TDT-0.6B-v3 and share the same base architecture and the losses $\mathcal{L}_{\text{sup}}$ and $\mathcal{L}_{\text{logit}}$. TranscribePsy-250M-EU adds the parts shown in red: the CAFE adapters, trained with $\mathcal{L}_{\text{CKA}}$, and the optional language gate. Each checkpoint is converted into a GGUF build and a Core ML build.}
    \label{fig:overview}
\end{figure}

In this report, we present the TranscribePsy-250M family, its on-device builds and their results on phones (Table~\ref{tab:family} and Figure~\ref{fig:overview}). The models are distilled from Parakeet-TDT-0.6B-v3 into a 254M-parameter FastConformer-TDT student~\citep{rekesh2023fastconformer,tdt2023}, initialized by structured pruning of the teacher~\citep{NEURIPS2024_48229913}. The family has two PyTorch checkpoints, each with a GGUF build and a Core ML build:

\begin{itemize}[leftmargin=*]
\item \textbf{TranscribePsy-250M-EU} covers the same 25 languages as its teacher, Parakeet-TDT-0.6B-v3: 23 of the 24 official languages of the European Union (all except Irish), and Russian and Ukrainian. They are Bulgarian, Croatian, Czech, Danish, Dutch, English, Estonian, Finnish, French, German, Greek, Hungarian, Italian, Latvian, Lithuanian, Maltese, Polish, Portuguese, Romanian, Russian, Slovak, Slovenian, Spanish, Swedish and Ukrainian. It is the 25-language CAFE model of \citet{liu2026cafe}: CAFE adds feature distillation through language-routed adapters and improves English and multilingual WER at the same time.
\item \textbf{TranscribePsy-250M-EU-sub} covers the eight MLS languages (Dutch, English, French, German, Italian, Polish, Portuguese and Spanish) and has the lowest WER in the family on these languages.
\item \textbf{TranscribePsy-250M-EU-gguf} and \textbf{TranscribePsy-250M-EU-sub-gguf} are 8-bit (Q8\_0) GGUF builds of the two checkpoints, tested on the CPU of Android and iOS phones.
\item \textbf{TranscribePsy-250M-EU-coreml} and \textbf{TranscribePsy-250M-EU-sub-coreml} are Core ML builds of the two checkpoints that run the encoder and the decoder on the Apple Neural Engine (ANE).
\end{itemize}

 We evaluate the two checkpoints on the Open ASR Leaderboard, MLS and Common Voice v25 against the teacher and eight other open models, and the on-device builds on six phones and on the ANE. All on-device builds run on the Parakeet engine of qvac-fabric-speech.cpp\footnote{\url{https://github.com/tetherto/qvac-fabric-speech.cpp}}.

\section{Models}
\label{sec:models}

\begin{table}[h]
\centering
\small
\caption{The TranscribePsy-250M family. Model size is the size on disk.}
\label{tab:family}
\setlength{\tabcolsep}{4pt}
\begin{threeparttable}
\begin{tabular}{l c l l r l}
\toprule
\multicolumn{1}{c}{Model} & Lang. & Format & Precision & \multicolumn{1}{c}{Size} & \multicolumn{1}{c}{Target} \\
\midrule
\href{https://huggingface.co/qvac/TranscribePsy-250M-EU}{TranscribePsy-250M-EU}\tnote{a} & 25 & NeMo & FP32 & 1.02\,GB & GPU, server, laptop \\
\href{https://huggingface.co/qvac/TranscribePsy-250M-EU-gguf}{TranscribePsy-250M-EU-gguf}\tnote{b} & 25 & GGUF & Q8\_0 & 307\,MB & phone (Android, iOS) \\
\href{https://huggingface.co/qvac/TranscribePsy-250M-EU-coreml}{TranscribePsy-250M-EU-coreml}\tnote{c} & 25 & Core ML & 6-bit palettized & 232\,MB & Apple Neural Engine \\
\href{https://huggingface.co/qvac/TranscribePsy-250M-EU-sub}{TranscribePsy-250M-EU-sub}\tnote{d} & 8 & NeMo & FP32 & 1.02\,GB & GPU, server, laptop \\
\href{https://huggingface.co/qvac/TranscribePsy-250M-EU-sub-gguf}{TranscribePsy-250M-EU-sub-gguf}\tnote{e} & 8 & GGUF & Q8\_0 & 305\,MB & phone (Android, iOS) \\
\href{https://huggingface.co/qvac/TranscribePsy-250M-EU-sub-coreml}{TranscribePsy-250M-EU-sub-coreml}\tnote{f} & 8 & Core ML & 6-bit palettized & 212\,MB & Apple Neural Engine \\
\bottomrule
\end{tabular}
\begin{tablenotes}\footnotesize
\item[a] \url{https://huggingface.co/qvac/TranscribePsy-250M-EU}
\item[b] \url{https://huggingface.co/qvac/TranscribePsy-250M-EU-gguf}
\item[c] \url{https://huggingface.co/qvac/TranscribePsy-250M-EU-coreml}
\item[d] \url{https://huggingface.co/qvac/TranscribePsy-250M-EU-sub}
\item[e] \url{https://huggingface.co/qvac/TranscribePsy-250M-EU-sub-gguf}
\item[f] \url{https://huggingface.co/qvac/TranscribePsy-250M-EU-sub-coreml}
\end{tablenotes}
\end{threeparttable}
\end{table}

Our contributions are:
\begin{itemize}[leftmargin=*]
\item \textbf{Compact and accurate multilingual ASR.} On the multilingual track of the Open ASR Leaderboard, TranscribePsy-250M-EU-sub is the smallest model on the current Pareto frontier of WER and model size, with an average WER of 6.52 over six languages at 0.25B parameters (Figure~\ref{fig:oasr-pareto})~\footnote{\url{https://huggingface.co/spaces/hf-audio/open_asr_leaderboard}}. With 254M parameters, TranscribePsy-250M-EU has the lowest WER among models of similar size in our evaluation on the 16 test sets of the Open ASR Leaderboard (8.02), MLS (6.58) and Common Voice v25 (21.56). On MLS, it also has a lower WER than Whisper-medium, Qwen3-ASR-0.6B, omniASR-CTC-1B v2, OWSM-CTC v4 and omniASR-LLM-300M v2, which are three to six times larger. TranscribePsy-250M-EU-sub lowers the MLS WER further to 5.87 (Section~\ref{sec:accuracy}).
\item \textbf{Fast on phone CPUs.} On six Android and iOS phones, the GGUF builds of both models have a lower real-time factor (RTF), latency and memory than all six other 8-bit systems, with an RTF of 0.026 to 0.075 (Section~\ref{sec:cpu}).
\item \textbf{Fast and small on the Apple Neural Engine.} TranscribePsy-250M-EU-sub-coreml is 212~MB, against 488.8~MB for Voz, the state-of-the-art Core ML build of Parakeet-TDT-0.6B-v3. Its RTF is 1.22 to 1.33 times lower than that of Voz on single utterances of 10 to 20~s and 1.42 to 1.48 times lower on a 583~s conversational recording from CORAAL (Section~\ref{sec:ane}).
\item \textbf{Open release.} All six models are released under the Apache 2.0 license.
\end{itemize}

\subsection{Architecture}

All six models share one base architecture as shown in Figure~\ref{fig:overview}: a FastConformer encoder~\citep{rekesh2023fastconformer} with 24 layers and model dimension 640, and a TDT decoder~\citep{tdt2023} with a prediction network and a joint network that predicts both the next token and its duration. The teacher, Parakeet-TDT-0.6B-v3~\citep{parakeet}, has the same depth with model dimension 1024 and 627M parameters. The base model has 253.95M parameters. TranscribePsy-250M-EU adds 0.50M parameters of CAFE adapters~\citep{liu2026cafe} (254.45M in total) and an optional language gate~\citep{liu2026cafe} of 0.50M parameters (Section~\ref{sec:cafe}).

\subsection{Training strategies}
\label{sec:train}

Training follows \citet{liu2026cafe} and has three parts: initialization from the teacher, distillation from the teacher and, for TranscribePsy-250M-EU only, CAFE feature distillation. TranscribePsy-250M-EU-sub does not use CAFE, for deployment reasons, and instead uses a different checkpoint selection for application use, described at the end of this section.

\paragraph{(1) Initialization.} The student is initialized by structured pruning of the teacher~\citep{NEURIPS2024_48229913, irigoyen26_interspeech}, so training starts from the teacher's representation rather than from random weights.

\paragraph{(2) Distillation.} The student is trained with a supervised transducer loss and logit distillation from the teacher:
\begin{equation}
\mathcal{L} = \mathcal{L}_{\text{sup}} + \lambda_{\text{logit}}\,\mathcal{L}_{\text{logit}}, \qquad
\mathcal{L}_{\text{logit}} = \tau^2 \sum_{c} p^{T}_{c}\big(\log p^{T}_{c} - \log p^{S}_{c}\big),
\end{equation}
where $p^{T}$ and $p^{S}$ are the teacher and student distributions, summed over the token and duration outputs, with $\lambda_{\text{logit}}{=}5$ and temperature $\tau{=}2$. TranscribePsy-250M-EU adds the CAFE feature loss to this objective. TranscribePsy-250M-EU-sub uses this objective without CAFE and is trained on the eight MLS languages only.

\paragraph{(3) CAFE feature distillation.}
\label{sec:cafe}
TranscribePsy-250M-EU uses CAFE~\citep{liu2026cafe}. A feature distillation loss based on Centered Kernel Alignment (CKA)~\citep{cortes2012cka,kornblith2019cka} lowers WER on the non-English languages but raises it on English when it updates the shared encoder. CAFE avoids this by keeping the feature loss out of the shared encoder:
\begin{itemize}[leftmargin=*]
\item \textbf{Language-routed adapters.} A residual bottleneck adapter~\citep{houlsby2019adapters} of rank 64 is inserted at encoder layers $\{3,7,11,15,19,23\}$. The adapters are applied to non-English utterances only, so the English output is the same as that of the encoder without adapters.
\item \textbf{Confined feature loss.} The CKA loss $\mathcal{L}_{\text{CKA}}$ between the adapted student features and the teacher features updates only the adapters. A stop-gradient keeps it out of the shared encoder, which is trained by the supervised and logit losses as usual.
\end{itemize}
On the Open ASR Leaderboard, CAFE lowers the average WER from 8.55 to 8.02 compared with the same model without adapters, and makes English WER more stable across checkpoints~\citep{liu2026cafe}.

At inference time, English audio uses the encoder without adapters and other languages use the adapters. When the language is unknown, a small gate makes this decision per utterance. It reads the output of encoder layer 11, applies attentive statistics pooling and a two-layer MLP, and predicts whether the utterance is non-English. With the gate, the Open ASR Leaderboard average rises from 8.02 to 8.07~\citep{liu2026cafe}.

\paragraph{Optimization.} TranscribePsy-250M-EU is trained for 350k steps on 48 NVIDIA H100 GPUs with AdamW, a Noam learning-rate schedule (peak learning rate about $1.2\times10^{-3}$, 10k warmup steps) and gradient accumulation of 3. Checkpoints are saved every 6k steps, and the released weights are the average of the last 7 checkpoints~\citep{polyak1992acceleration,vaswani2017attention,izmailov2018swa,wortsman2022model}. Averaging the weights of several checkpoints reduces the noise of any single one and needs no additional training. It is a common choice for ASR models~\citep{shinayama26_interspeech,zhou-etal-2024-copyne,gaido-etal-2024-mosel,lam-etal-2025-prepending,chen-etal-2024-m3av}. Averaging the last 5 or 10 checkpoints instead of 7 changes the Open ASR Leaderboard average only slightly, which stays between 8.02 and 8.06~\citep{liu2026cafe}. Full details are given in \citet{liu2026cafe}.

\paragraph{TranscribePsy-250M-EU-sub.} This model is trained in a separate run from TranscribePsy-250M-EU. It differs from CAFE-8lang, the eight-language model of \citet{liu2026cafe}, in the training strategy, the model averaging strategy and the model structure. Without CAFE, the model shows the trade-off between English and the other languages that we observed in \citet{liu2026cafe}, so we use early stopping based on validation results instead. We hold out part of the training data as a validation set, which is not used for training. In our experiments, early stopping only reduces this trade-off and does not solve it.  A checkpoint is evaluated on the validation set every 3k steps. Training continues until the validation performance fails to improve for 5 consecutive evaluations, and the best checkpoint selected during this stage is used to initialize the subsequent fine-tuning stage. The model is then fine-tuned for an additional 50k steps using the human transcripts. Human transcripts are human-annotated transcripts, which come from LibriSpeech, MLS, Common Voice, National Speech Corpus, Europarl-ASR, AMI, and VCTK. For each stage, we independently average the weights of the 8 best-performing checkpoints on the validation set, resulting in two averaged models: one from the initial training stage and one from the fine-tuning stage on human transcripts. Finally, following WiSE-FT~\citep{wortsman2022robust}, we average the weights of these two averaged models using a mixing coefficient of 0.5.

\begin{table}[t]
\centering
\footnotesize
\caption{Training data of TranscribePsy-250M-EU by corpus~\citep{liu2026cafe}.}
\label{tab:data}
\begin{tabular}{l c r}
\toprule
Corpus & Languages & Hours \\
\midrule
VoxPopuli~\citep{wang2021voxpopuli} & 23 & 373,686 \\
YODAS~\citep{li2023yodas} & 23 & 104,306 \\
Multilingual LibriSpeech~\citep{pratap2020mls} & 8 & 50,686 \\
Libri-Light~\citep{kahn2020librilight} & en & 23,735 \\
Common Voice v25~\citep{ardila2020commonvoice} & 24 & 6,492 \\
National Speech Corpus~\citep{koh2019nsc} & en & 3,098 \\
Europarl-ASR~\citep{garcesdiazmunio21_interspeech} & en & 1,016 \\
LibriSpeech~\citep{panayotov2015librispeech} & en & 961 \\
AMI~\citep{carletta2006ami} & en & 77 \\
VCTK & en & 41 \\
\midrule
Total & 25 & 564,102 \\
\bottomrule
\end{tabular}
\end{table}

\subsection{Training data}
\label{sec:data}

TranscribePsy-250M models are trained on 116.9M utterances (564k hours) in 25 languages from 10 public corpora (Table~\ref{tab:data}). English is the largest language, with 35\% of the hours, but sampling reduces it to about 14\% of the training frames. The data largely follow those of the teacher. We leave out YouTube-Commons and Fisher~\citep{cieri2004fisher} in this early release to avoid commercial-use and redistribution risks. No test data is used for training, so that our results on public test sets are comparable with those of other open-source models. For Common Voice, we also remove every training clip that shares an utterance, a speaker or a transcript with the test set. \citet{liu2026cafe} give the hours and utterances per language and per corpus, the statistics of all test sets, and the full procedure for keeping test material out of training. TranscribePsy-250M-EU-sub is trained on the eight MLS languages of the same data.

\section{On-device deployment}
\label{sec:deploy}

All on-device builds run on the Parakeet engine of qvac-fabric-speech.cpp\footnote{\url{https://github.com/tetherto/qvac-fabric-speech.cpp}}, a C++ inference engine built on ggml. The two GGUF builds are tested with slightly different versions of the engine. The two Core ML builds differ in model structure, so the engine runs them with different designs (Section~\ref{sec:ane}). qvac-fabric-speech.cpp has added three features that these builds use. Two of them are described below, and the third, windowed encoding of long recordings, is described in Section~\ref{sec:window}.

\subsection{\texorpdfstring{GGUF builds}{GGUF builds}}

TranscribePsy-250M-EU-sub-gguf stores all weights in Q8\_0, an 8-bit block quantization format of ggml, in a single 305~MB file~\citep{choi26_interspeech, 11656827}. We test it on the CPU of Android and iOS phones. Q8\_0 quantization results in a WER difference of 0.03 on a 400-utterance subset of the MLS test sets (50 per language), indicating no meaningful loss in accuracy compared with the FP32 model. TranscribePsy-250M-EU-gguf (307~MB) also stores the CAFE adapters and the language gate (Section~\ref{sec:ane}).

\paragraph{Mel front-end with bounded memory.} A front-end that processes the whole recording at once allocates three buffers whose size grows with the audio length: a pre-emphasized copy of the waveform, a padded copy, and the power spectrogram. Measured on the mel stage alone, they take about 0.16~MiB per second of audio. The front-end added to qvac-fabric-speech.cpp computes the short-time Fourier transform in blocks of 1024 frames over one fixed buffer of about 1.7~MB, and leaves the computation of each frame unchanged. It also frees the working memory of the front-end after use and reserves the memory for the encoder output in advance. Together, these changes lower the peak memory on a 10-second utterance by 8 to 9\% on both Android and iOS. Of this saving, the three buffers account for only about 1.6~MiB at 10~s, but their share grows with the audio length: on the 583.25~s recording, the measured footprint on the ANE falls from 267.8 to 147.4~MiB (Table~\ref{tab:anesteps}). This front-end does not change the transcripts.

\subsection{Core ML build for the Apple Neural Engine}
\label{sec:coreml}

TranscribePsy-250M-EU-sub-coreml runs the encoder and the decoder on the ANE and the mel front-end on the CPU. It has three files, which must be placed in the same directory:
\begin{itemize}[leftmargin=*]
\item a 17.3~MB GGUF file with the vocabulary, the mel filterbank, the decoder weights and the model configuration, but no encoder weights;
\item the Core ML encoder (187.4~MB), exported with a fixed input of 1500 mel frames (15~s, released) or 2000 mel frames (20~s);
\item the Core ML decoder (7.6~MB).
\end{itemize}
All weight matrices, including the joint output projection of the decoder, are 6-bit palettized (lookup-table quantization). Only small tensors such as biases and normalization parameters stay in FP16. The package is 212~MB in total. The Core ML files use the iOS~18 model format (specification version 9), so they require iOS~18 or macOS~15 or later. The 6-bit decoder causes no measurable loss in accuracy in our test: replacing the Q8\_0 decoder weights with 6-bit weights changes the WER on the same 400-utterance MLS subset by only 0.03 points, and on two English long-form CORAAL recordings by $-0.29$ to $+0.07$ points.

\begin{figure}[t]
    \centering
    \includegraphics[width=0.50\linewidth]{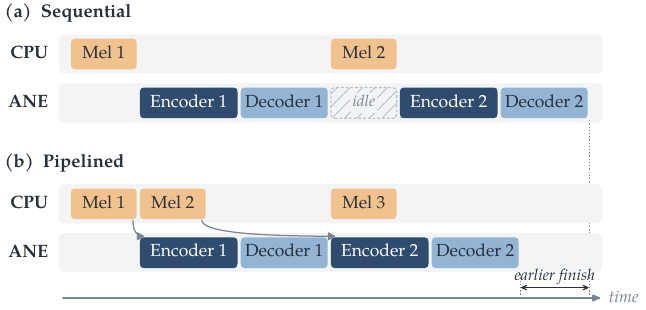}
    \caption{Schematic of the Core ML pipeline on a list of utterances. (a) Without pipelining, the ANE waits while the CPU computes the mel features of the next utterance. (b) In qvac-fabric-speech.cpp, the CPU computes the mel features of utterance $i{+}1$ while the ANE encodes and decodes utterance $i$, so the list is finished earlier.}
    \label{fig:anepipe}
\end{figure}

\paragraph{Batched decoder on the ANE.} The ANE runs models with fixed input shapes. The engine therefore cuts the audio at pauses into segments of at most 15~s, encodes each segment independently, and decodes the segments together with a TDT decoder that processes 16 segments per call. The transcripts of the segments are then joined. An utterance shorter than 15~s is padded to one full segment. When the engine transcribes a list of utterances, it computes the mel features of the next utterance on the CPU while the current one runs on the ANE (Figure~\ref{fig:anepipe}).

\paragraph{Accuracy of the builds.} Table~\ref{tab:buildwer} compares the builds with the PyTorch checkpoints on the 160 on-device utterances. The GGUF builds give the same WER as the PyTorch checkpoints on these 160 utterances. The Core ML builds differ from them by $-0.26$ to $+0.54$ points.

\begin{table}[t]
\centering
\footnotesize
\caption{WER (\%) $\downarrow$ of the PyTorch checkpoints and their on-device builds on the 160 MLS utterances, 20 per language (Section~\ref{sec:evaldetails}). The PyTorch checkpoints run on an NVIDIA H100 GPU. For Core ML, 15~s and 20~s give the fixed input length of the exported encoder. Lower is better.}
\label{tab:buildwer}
\begin{tabular}{l c c c c}
\toprule
& \multicolumn{1}{c}{PyTorch} & \multicolumn{1}{c}{GGUF} & \multicolumn{2}{c}{Core ML (6-bit palettized)} \\
\cmidrule(lr){4-5}
\multicolumn{1}{c}{Model} & FP32 & Q8\_0 & 15~s & 20~s \\
\midrule
TranscribePsy-250M-EU-sub & 7.43 & 7.43 & 7.97 & 7.53 \\
TranscribePsy-250M-EU & 8.09 & 8.09 & 7.92 & 7.83 \\
\bottomrule
\end{tabular}
\end{table}

\section{Experiments}
\label{sec:exp}

\subsection{Evaluation details}
\label{sec:evaldetails}

\paragraph{Baseline systems.} For accuracy, we compare with the teacher, Parakeet-TDT-0.6B-v3, and eight open models: Whisper-small and Whisper-medium~\citep{radford2023whisper}, OWSM v4 small and OWSM-CTC v4~\citep{peng2025owsm,peng2024owsmctc}, omniASR-CTC-300M v2, omniASR-CTC-1B v2 and omniASR-LLM-300M v2~\citep{omnilingualasr2025}, and Qwen3-ASR-0.6B~\citep{qwen3asr}.

On the phone CPU, every model runs as an 8-bit build. Whisper models run as Q8\_0 models in whisper.cpp\footnote{\url{https://huggingface.co/ggerganov/whisper.cpp/resolve/main/ggml-small-q8_0.bin} and \url{https://huggingface.co/ggerganov/whisper.cpp/resolve/main/ggml-medium-q8_0.bin}.} with beam search (beam size 5). Parakeet-TDT-0.6B-v3\footnote{\url{https://huggingface.co/nvidia/parakeet-tdt-0.6b-v3}, converted to a Q8\_0 GGUF model (750~MB).} runs in the same Parakeet engine of qvac-fabric-speech.cpp as our GGUF builds. Qwen3-ASR-0.6B runs in llama.cpp with libmtmd, from the official Q8\_0 GGUF model\footnote{\url{https://huggingface.co/ggml-org/Qwen3-ASR-0.6B-GGUF}. We remove the duplicated copy of the tied output embedding, which reduces the size from 1019~MB to 854~MB without changing the outputs.}. omniASR-CTC-1B v2 runs in CrispASR from a Q8\_0 GGUF model\footnote{\url{https://huggingface.co/cstr/omniASR-CTC-1B-v2-GGUF}.}. omniASR-CTC-300M v2 runs in ONNX Runtime with INT8 weights\footnote{\url{https://huggingface.co/OpenVoiceOS/omnilingual-asr-ctc-300m-onnx}. The published INT8 model uses the \texttt{ConvInteger} operator, which the Android CPU execution provider of ONNX Runtime does not implement. We therefore quantize the FP32 export again with dynamic INT8 quantization of the MatMul operators only (366~MB).}. OWSM is not included because no on-device build is available during our testing.

On the ANE, we compare with Voz\footnote{\url{https://huggingface.co/desert-ant-labs/voz}}, an on-device ASR model from Desert Ant Labs that converts and compresses Parakeet-TDT-0.6B-v3 to run on phones, laptops and in the browser, with every step on the ANE on Apple devices. To our knowledge, it is the current state of the art among Core ML ASR models. Voz keeps the weight values of Parakeet-TDT-0.6B-v3 unchanged, uses the same 6-bit palettization as our Core ML builds and a fixed 15~s window, and covers 25 languages.

\paragraph{Benchmarks.} We use four groups of test sets. The first two use the full test sets.
\begin{enumerate}[leftmargin=*]
\item \textbf{Open ASR Leaderboard}~\citep{srivastav2025openasr}: the mean of the English short-form mean (7 sets: AMI, Earnings-22, GigaSpeech, LibriSpeech clean and other, SPGISpeech, VoxPopuli) and the multilingual mean (FLEURS~\citep{conneau2023fleurs} in 5 languages and MLS in 4 languages). We also report the English long-form sets of the leaderboard (Earnings-21, Earnings-22, TED-LIUM and CORAAL), which are not part of its score. Separately, we report the updated multilingual track of the October 2026 version of the leaderboard: 16 test sets from FLEURS, MCV (CoVoST-2) and MLS in six languages.
\item \textbf{Multilingual test sets}: MLS-8, the mean over the eight MLS test sets, and Common Voice v25, the mean over 24 languages.
\item \textbf{On-device utterances}: a fixed set of 160 MLS test utterances, 20 per language, with lengths of 10 to 20~s (2428~s in total).
\item \textbf{On-device long-form}: one 583.25~s conversational recording from CORAAL~\citep{kendall2023coraal}, \texttt{ROC\_se0\_ag2\_m\_01\_4}. The study of window length and overlap (Section~\ref{sec:window}) adds four more long-form recordings.
\end{enumerate}

\paragraph{Devices.} We test on six phones through AWS Device Farm\footnote{\url{https://aws.amazon.com/device-farm/}}: Samsung Galaxy S26 Ultra (Snapdragon 8 Elite Gen 5), Samsung Galaxy S25 Ultra (Snapdragon 8 Elite), Google Pixel 10 (Tensor G5), Google Pixel 9 (Tensor G4), iPhone 17 Pro Max (A19 Pro) and iPhone 15 (A16). The GGUF builds and the baselines run on the CPU with 6 threads; on iOS, Metal is disabled. TranscribePsy-250M-EU-sub-coreml and Voz run on the two iPhones, and both apps use the same measurement code. TranscribePsy-250M-EU-coreml runs on the iPhone 17 Pro Max.

\paragraph{Evaluation metrics.} Except for the October 2026 multilingual track, which we evaluate with the official leaderboard scripts (NeMo 2.7.2), all WERs are computed in-house with one decoding and scoring pipeline, and the official Open ASR Leaderboard text normalizer is applied to both hypotheses and references. On the GPU, we report the inference cost measured as in \citet{liu2026cafe}. On phones, we report:
\begin{itemize}[leftmargin=*]
\item \textbf{RTF}: the mean over utterances of compute time divided by audio duration, excluding model loading. Lower is faster.
\item \textbf{Latency}: the mean wall-clock time per utterance, with or without the cold start depending on the platform (see the notes to Table~\ref{tab:cpu}).
\item \textbf{Cold start}: the model loading time.
\item \textbf{Memory @10\,s}: the peak memory of a separate run on a single 10.06~s utterance. Android reports the resident set size (VmRSS) and iOS the physical footprint, which also counts compressed pages and app frameworks, so the two platforms are not comparable.
\item \textbf{Model size}: the file size in MB ($10^6$ bytes).
\end{itemize}
On the ANE, cold start includes the Core ML model specialization (compiling the model for the ANE of the device) for the ANE, and RTF is computed from wall-clock time. The physical footprint does not count weights that reside on the ANE, for any model. We therefore report peak memory as the measured peak footprint plus the size of the Core ML model files: 186.0~MiB for TranscribePsy-250M-EU-sub-coreml, 202.0~MiB for TranscribePsy-250M-EU-coreml, and 456.1~MiB for Voz. It is computed the same way for all models for a fair comparison.

\paragraph{Repeated runs.} All on-device results are best 3 out of 5 all kept: each test is run five times, and we keep the three runs with the lowest mean RTF. This is to reduce the effect of thermal throttling. We report the mean $\pm$ sample standard deviation. Single runs are marked as such: the study of window length and overlap (Section~\ref{sec:window}) and steps 1 and 2 in Table~\ref{tab:anesteps}.

\subsection{Accuracy}
\label{sec:accuracy}

\begin{table}[t]
    \centering\fontsize{8pt}{8.2pt}\selectfont
    \setlength{\tabcolsep}{4pt}
    \renewcommand{\arraystretch}{0.62}
    \resizebox{\textwidth}{!}{%
    \begin{tabular}{@{}l r !{\vrule width 0.6pt} r r r r r !{\vrule width 0.6pt} r r r r r@{}}
    \toprule
     & \multicolumn{1}{c}{\makecell{Parakeet\\(teacher)}} & \multicolumn{1}{c}{\makecell{Whisper\\medium}} & \multicolumn{1}{c}{\makecell{omniASR-LLM\\300M v2}} & \multicolumn{1}{c}{\makecell{OWSM-CTC\\v4}} & \multicolumn{1}{c}{\makecell{Qwen3-ASR\\0.6B}} & \multicolumn{1}{c}{\makecell{omniASR-CTC\\1B v2}} & \multicolumn{1}{c}{\makecell{Whisper\\small}} & \multicolumn{1}{c}{\makecell{omniASR-CTC\\300M v2}} & \multicolumn{1}{c}{\makecell{OWSM\\v4 small}} & \multicolumn{1}{c}{\makecell{\textbf{TranscribePsy}\\\textbf{250M-EU}}} & \multicolumn{1}{c}{\makecell{\textbf{TranscribePsy}\\\textbf{250M-EU-sub}}} \\
    \midrule
    Number of languages & 25 & $\sim$100 & $>$1600 & 75 & 30 & $>$1600 & $\sim$100 & $>$1600 & 75 & 25 & 8 \\
    \midrule
    Params (M) $\downarrow$ & 627 & 764 & 1{,}632 & 1{,}011 & 782 & 976 & 242 & 326 & 370 & 254 & 254 \\
    RTFx bs1 $\uparrow$ & 198 & 21 & 10 & 590 & 18 & 513 & 35 & 848 & 39 & 213 & 221 \\
    RTFx bs32 $\uparrow$ & 2{,}520 & 386 & 117 & 1{,}282 & 310 & 2{,}142 & 546 & 3{,}405 & 37 & 2{,}602 & 2{,}657 \\
    P50 lat.\ bs1 (s) $\downarrow$ & 0.095 & 0.704 & 1.990 & 0.033 & 1.070 & 0.037 & 0.417 & 0.024 & 0.501 & 0.089 & 0.088 \\
    Peak mem (MB) $\downarrow$ & 3{,}310 & 6{,}932 & 17{,}310 & 25{,}803 & 6{,}266 & 16{,}033 & 2{,}617 & 14{,}802 & 2{,}505 & 2{,}593 & 2{,}593 \\
    \midrule\midrule
    \multicolumn{12}{l}{\emph{Open ASR Leaderboard - English short-form (7)}}\\
    AMI & 11.44 & 38.96 & 26.03 & 13.12 & 10.96 & 24.24 & 53.35 & 32.51 & 15.47 & 13.91$^{*}$ & 12.37$^{*}$ \\
    Earnings-22 & 11.19 & 11.49 & 16.90 & 13.89 & 10.76 & 19.79 & 13.21 & 26.33 & 14.48 & 13.55 & 14.77 \\
    GigaSpeech & 9.57 & 10.05 & 12.83 & 10.87 & 8.37 & 15.80 & 10.56 & 22.84 & 11.17 & 11.72$^{*}$ & 11.23$^{*}$ \\
    LibriSpeech clean & 1.93 & 2.58 & 2.16 & 2.60 & 1.75 & 2.83 & 2.59 & 4.71 & 2.56 & 2.48 & 2.14 \\
    LibriSpeech other & 3.59 & 4.87 & 6.54 & 4.88 & 4.08 & 6.67 & 6.60 & 11.86 & 5.98 & 5.81 & 4.81 \\
    SPGISpeech & 3.98 & 2.92 & 5.82 & 2.57 & 2.79 & 7.37 & 3.24 & 14.05 & 2.79 & 7.98 & 8.77 \\
    VoxPopuli & 6.14 & 7.63 & 8.71 & 7.35 & 6.82 & 8.79 & 7.85 & 13.28 & 8.65 & 7.76 & 7.42 \\
    \rowcolor{avgcol} category mean (7) & 6.83 & 11.21 & 11.28 & \underline{7.90} & \textbf{6.50} & 12.21 & 13.91 & 17.94 & \textbf{8.73} & 9.03 & \underline{8.79} \\
    \midrule
    \multicolumn{12}{l}{\emph{Open ASR Leaderboard - English long-form (4 sets; CORAAL as 8 subsets)}}\\
    Earnings-21 & 10.21 & 12.52 & 21.30 & 9.82 & 9.20 & 52.02 & 14.07 & 31.14 & 10.80 & 12.31 & 11.80 \\
    Earnings-22 & 14.52 & 16.73 & 24.31 & 13.62 & 13.59 & 53.60 & 17.98 & 40.19 & 15.24 & 14.76 & 14.21 \\
    TED-LIUM & 2.74 & 3.10 & 11.20 & 3.38 & 2.89 & 52.95 & 3.52 & 31.48 & 4.06 & 4.08 & 3.72 \\
    CORAAL mean (8) & 15.59 & 32.76 & 37.20 & 22.06 & 17.98 & 60.71 & 31.27 & 66.97 & 21.94 & 22.25 & 20.83 \\
    \quad ATL & 16.69 & 39.45 & 40.75 & 24.11 & 18.20 & 55.15 & 34.57 & 72.58 & 23.63 & 22.77 & 21.11 \\
    \quad DCA & 19.00 & 39.57 & 40.81 & 26.22 & 21.71 & 64.03 & 39.34 & 67.28 & 26.05 & 25.86 & 24.33 \\
    \quad DCB & 11.72 & 23.40 & 34.54 & 16.93 & 13.70 & 60.98 & 25.31 & 63.50 & 17.74 & 18.35 & 17.16 \\
    \quad DTA & 19.61 & 36.16 & 42.01 & 29.29 & 22.76 & 62.19 & 38.86 & 75.00 & 27.95 & 28.13 & 26.47 \\
    \quad LES & 15.47 & 33.06 & 36.95 & 21.43 & 18.04 & 58.62 & 29.94 & 65.49 & 20.86 & 21.77 & 20.49 \\
    \quad PRV & 22.36 & 43.39 & 46.82 & 31.41 & 26.92 & 72.71 & 41.13 & 79.68 & 30.64 & 31.01 & 29.13 \\
    \quad ROC & 8.16 & 19.41 & 23.31 & 10.96 & 9.41 & 64.91 & 16.46 & 54.70 & 11.61 & 12.75 & 11.90 \\
    \quad VLD & 11.71 & 27.64 & 32.38 & 16.11 & 13.11 & 47.10 & 24.51 & 57.57 & 17.06 & 17.38 & 16.03 \\
    \rowcolor{avgcol} category mean (4) & 10.77 & 16.28 & 23.50 & \underline{12.22} & \textbf{10.91} & 54.82 & 16.71 & 42.45 & \underline{13.01} & 13.35 & \textbf{12.64} \\
    \midrule
    \multicolumn{12}{l}{\emph{Open ASR Leaderboard - Multilingual: FLEURS (5)}}\\
    de & 4.25 & 4.66 & 7.99 & 8.26 & 5.54 & 7.46 & 7.61 & 14.53 & 10.08 & 7.61 & 6.58 \\
    es & 3.27 & 3.12 & 5.39 & 5.59 & 4.47 & 5.33 & 4.67 & 9.56 & 8.21 & 5.38 & 4.76 \\
    fr & 4.72 & 6.89 & 11.25 & 9.79 & 7.07 & 10.84 & 11.52 & 21.23 & 13.16 & 9.83 & 8.24 \\
    it & 2.45 & 3.56 & 5.47 & 5.76 & 4.62 & 4.87 & 16.02 & 9.46 & 6.87 & 4.43 & 3.76 \\
    pt & 4.54 & 4.29 & 7.70 & 7.42 & 6.08 & 7.19 & 6.27 & 13.63 & 8.76 & 7.74 & 7.32 \\
    \rowcolor{avgcol} category mean (5) & 3.85 & \textbf{4.50} & 7.56 & 7.36 & \underline{5.56} & 7.14 & 9.22 & 13.68 & 9.42 & \underline{7.00} & \textbf{6.13} \\
    \midrule
    \multicolumn{12}{l}{\emph{Open ASR Leaderboard - Multilingual: MLS (4)}}\\
    es & 4.40 & 4.77 & 4.80 & 6.44 & 6.80 & 4.20 & 6.89 & 7.25 & 7.61 & 4.74 & 4.20 \\
    fr & 5.13 & 7.17 & 6.82 & 8.31 & 8.54 & 6.94 & 10.93 & 12.95 & 11.05 & 4.85 & 4.07 \\
    it & 8.52 & 10.58 & 7.25 & 14.14 & 14.76 & 6.51 & 16.02 & 10.73 & 14.49 & 7.37 & 6.58 \\
    pt & 7.67 & 10.33 & 11.50 & 11.55 & 14.03 & 11.05 & 15.37 & 15.81 & 14.83 & 11.07 & 10.41 \\
    \rowcolor{avgcol} category mean (4) & 6.43 & 8.21 & \underline{7.59} & 10.11 & 11.03 & \textbf{7.18} & 12.30 & 11.69 & 12.00 & \underline{7.01} & \textbf{6.32} \\
    \midrule
    \rowcolor{avg2col} \makecell[l]{EN short-form \&\\Multilingual mean} & 5.99 & 8.79 & 9.43 & \underline{8.32} & \textbf{7.40} & 9.68 & 12.34 & 15.31 & 9.72 & \underline{8.02} & \textbf{7.50} \\
    \midrule\midrule
    \multicolumn{12}{l}{\emph{Multilingual LibriSpeech (MLS-8)}}\\
    en & 4.82 & 6.21 & 8.68 & 6.75 & 5.77 & 9.20 & 7.66 & 15.10 & 7.96 & 6.48 & 5.68 \\
    de & 5.79 & 5.75 & 7.02 & 10.36 & 8.18 & 6.69 & 9.35 & 11.02 & 10.43 & 6.59 & 5.99 \\
    nl & 11.24 & 11.42 & 6.92 & 11.22 & 16.69 & 7.93 & 16.54 & 12.89 & 11.64 & 5.89 & 5.09 \\
    pl & 5.74 & 5.89 & 9.32 & 16.39 & 26.02 & 9.18 & 9.26 & 9.39 & 16.72 & 5.63 & 4.89 \\
    es & 4.39 & 4.76 & 4.80 & 6.44 & 6.80 & 4.20 & 6.90 & 7.25 & 7.61 & 4.74 & 4.21 \\
    fr & 5.07 & 7.18 & 6.82 & 8.31 & 8.54 & 6.94 & 10.94 & 12.95 & 11.05 & 4.87 & 4.06 \\
    it & 8.53 & 10.60 & 7.25 & 14.14 & 14.76 & 6.51 & 16.06 & 10.73 & 14.49 & 7.37 & 6.57 \\
    pt & 7.69 & 10.28 & 11.50 & 11.55 & 14.03 & 11.05 & 15.37 & 15.81 & 14.83 & 11.04 & 10.46 \\
    \rowcolor{avg2col} mean (8) & 6.66 & \underline{7.76} & 7.79 & 10.65 & 12.60 & \textbf{7.71} & 11.51 & 11.89 & 11.84 & \underline{6.58} & \textbf{5.87} \\
    \midrule\midrule
    \multicolumn{12}{l}{\emph{Common Voice v25 (24)}}\\
    bg & 18.21 & 23.76 & 12.87 & 46.54 & N/A & 16.64 & 41.00 & 30.08 & 52.54 & 18.20 & N/A \\
    cs & 5.92 & 18.30 & 9.61 & 23.05 & 42.79 & 10.53 & 33.55 & 20.33 & 27.39 & 12.47 & N/A \\
    da & 40.38 & 44.38 & 40.56 & 66.55 & 55.37 & 42.77 & 52.21 & 52.46 & 74.82 & 43.70 & N/A \\
    de & 4.40 & 7.83 & 10.58 & 8.83 & 8.30 & 10.02 & 13.97 & 19.29 & 10.71 & 8.83 & 7.37 \\
    el & 18.23 & 22.76 & 13.51 & 62.36 & 52.11 & 25.40 & 29.88 & 37.23 & 65.56 & 32.80 & N/A \\
    en & 8.47 & 12.38 & 18.94 & 11.45 & 9.67 & 19.78 & 17.18 & 31.20 & 14.22 & 13.94 & 12.67 \\
    es & 3.76 & 7.15 & 7.53 & 7.20 & 6.58 & 7.83 & 11.63 & 14.23 & 9.34 & 7.22 & 5.99 \\
    et & 22.29 & 44.33 & 22.62 & 53.75 & N/A & 20.79 & 69.50 & 39.42 & 52.14 & 27.37 & N/A \\
    fi & 48.76 & 53.14 & 51.97 & 64.14 & 72.67 & 52.67 & 58.76 & 58.49 & 67.07 & 54.29 & N/A \\
    fr & 7.33 & 18.85 & 14.28 & 12.31 & 11.75 & 15.18 & 26.92 & 24.82 & 16.22 & 11.64 & 9.99 \\
    hu & 6.55 & 18.90 & 11.02 & 35.12 & 55.36 & 13.44 & 36.10 & 26.10 & 36.78 & 11.79 & N/A \\
    it & 3.59 & 8.62 & 8.97 & 8.18 & 8.70 & 8.78 & 16.81 & 16.28 & 10.24 & 7.15 & 5.94 \\
    lt & 16.60 & 50.51 & 22.56 & 60.22 & N/A & 26.23 & 73.12 & 45.25 & 65.21 & 25.68 & N/A \\
    lv & 36.08 & 33.94 & 18.87 & 55.13 & N/A & 21.05 & 55.98 & 36.61 & 58.51 & 17.79 & N/A \\
    mt & 12.16 & 93.16 & 11.79 & 62.61 & N/A & 17.77 & 109.40 & 31.01 & 73.66 & 46.73 & N/A \\
    nl & 4.21 & 6.53 & 6.98 & 8.07 & 10.11 & 7.70 & 12.66 & 16.74 & 12.11 & 6.04 & 4.55 \\
    pl & 8.53 & 15.31 & 15.81 & 20.25 & 30.20 & 15.53 & 20.74 & 25.53 & 24.85 & 15.91 & 13.52 \\
    pt & 8.04 & 9.85 & 12.16 & 8.91 & 10.92 & 12.87 & 22.75 & 23.69 & 13.01 & 10.94 & 9.02 \\
    ro & 10.79 & 22.13 & 13.35 & 20.10 & 42.23 & 12.97 & 31.82 & 23.80 & 34.09 & 22.46 & N/A \\
    ru & 5.54 & 9.44 & 12.93 & 9.06 & 12.96 & 14.86 & 16.42 & 32.45 & 14.68 & 14.62 & N/A \\
    sk & 8.36 & 40.31 & 15.70 & 33.79 & N/A & 25.43 & 52.97 & 34.31 & 41.75 & 21.68 & N/A \\
    sl & 49.60 & 33.42 & 17.71 & 34.86 & N/A & 25.05 & 45.02 & 48.08 & 42.90 & 26.51 & N/A \\
    sv-SE & 17.59 & 12.13 & 17.90 & 35.41 & 37.47 & 17.22 & 21.15 & 33.36 & 41.65 & 17.99 & N/A \\
    uk & 30.09 & 39.44 & 37.12 & 41.03 & N/A & 41.06 & 46.62 & 52.84 & 46.21 & 41.70 & N/A \\
    \rowcolor{avg2col} mean all (24) & 16.48 & 26.94 & \textbf{17.72} & 32.87 & N/A & \underline{20.07} & 38.17 & \underline{32.23} & 37.74 & \textbf{21.56} & N/A \\
    \bottomrule
    \end{tabular}%
    }
    \par\vspace{3pt}
    {\raggedright $^{*}$All models in this table are evaluated on exactly the same test data with the same text normalization, so the comparison is fair. The four MLS test sets in the Open ASR Leaderboard use the same audio as their corresponding MLS-8 sets. However, the results may slightly differ due to separate batched inference runs, in which padding can alter a small number of greedy decoding outputs~\cite{liu2026cafe}. The Open ASR Leaderboard updated its AMI and GigaSpeech test sets in July 2026 (\texttt{ami\_cleaned} and \texttt{gigaspeech\_cleaned}). On the updated sets, TranscribePsy-250M-EU obtains 12.69 and 10.78 (1.22 and 0.94 lower), and TranscribePsy-250M-EU-sub obtains 11.11 and 10.29 (1.26 and 0.94 lower).\par}
    \vspace{3pt}
    \caption{WER (\%) $\downarrow$ on all test sets, and inference cost on one NVIDIA H100 GPU with 4000 MLS utterances of at most 30\,s. Except for TranscribePsy-250M-EU-sub, all results are taken from \citet{liu2026cafe}, where TranscribePsy-250M-EU is reported as CAFE. RTFx is the total audio duration divided by the total compute time, at batch size 1 and 32. P50 latency is the median time per utterance at batch size 1, and peak memory is the maximum GPU memory at batch size 32. In each row of means, bold marks the best and underline the second best among the larger models (Whisper-medium to omniASR-CTC-1B v2) and among the models of similar size (Whisper-small to TranscribePsy-250M-EU-sub). N/A marks languages outside the language set of a model. Long-form results for omniASR v2 use 40\,s windows, the maximum input length of omniASR v2. For Qwen3-ASR-0.6B, we first tested its native 1200\,s windows, but it produced repetition loops or stopped early (WER of about 90 to 115\%), as also reported for Whisper~\citep{ahn26b_interspeech}. We therefore use the same 40\,s windows as for omniASR v2 and report these results.}
    \label{tab:wer}
\end{table}

\begin{figure}[h]
    \centering
    \includegraphics[width=\linewidth]{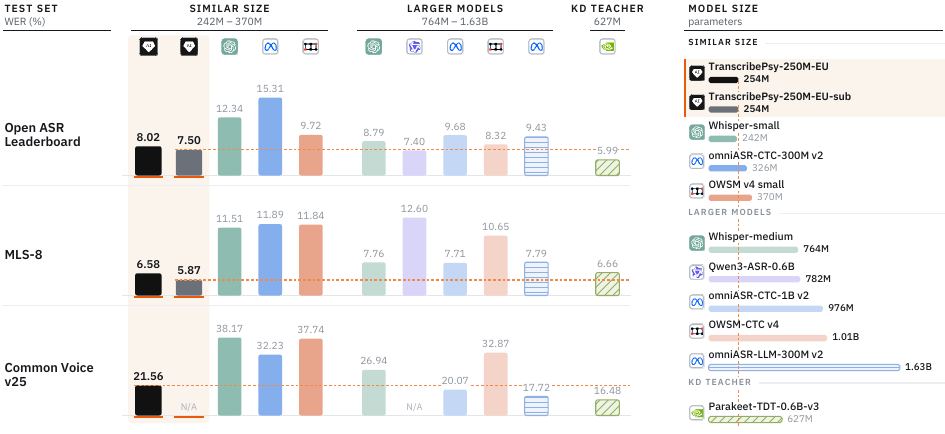}
    \caption{WER (\%) of all models in Table~\ref{tab:wer} on the Open ASR Leaderboard, MLS-8 and Common Voice v25, grouped into models of similar size, larger models and the teacher. The right panel gives the number of parameters of each model. N/A marks models that do not cover all languages of a test set. Lower is better.}
    \label{fig:wer}
\end{figure}

\paragraph{Results.} Table~\ref{tab:wer} and Figure~\ref{fig:wer} give the results. Among models of similar size other than TranscribePsy-250M-EU-sub, TranscribePsy-250M-EU has the lowest WER on the Open ASR Leaderboard (8.02), MLS-8 (6.58) and Common Voice v25 (21.56), against 9.72, 11.51 and 32.23 for the best of Whisper-small, omniASR-CTC-300M v2 and OWSM v4 small. OWSM v4 small is slightly better on English, both short-form (8.73 against 9.03) and long-form (13.01 against 13.35). On MLS-8, TranscribePsy-250M-EU also has a lower WER than all five larger models, the best of which is omniASR-CTC-1B v2 at 7.71. On Common Voice v25, omniASR-LLM-300M v2 (17.72) and omniASR-CTC-1B v2 (20.07) are better; they are about six and four times larger. Among the larger models, Qwen3-ASR-0.6B is the best on English (6.50 short-form, 10.91 long-form).

TranscribePsy-250M-EU-sub has the same size but covers eight languages only, and has the lowest WER in the family on them: 7.50 on the Open ASR Leaderboard and 5.87 on MLS-8. It improves on TranscribePsy-250M-EU on every MLS language, on each of the eight Common Voice languages and on English long-form (12.64 against 13.35).

The teacher, Parakeet-TDT-0.6B-v3, reaches 6.83 on English short-form, 5.14 on the multilingual sets and 6.66 on MLS-8. TranscribePsy-250M-EU is thus close to the teacher on MLS-8 (6.58) and behind it on English short-form (9.03). The gap is largest on SPGISpeech, which is consistent with the training data leaving out Fisher and YouTube-Commons (Section~\ref{sec:data}).

\begin{table}[h]
\centering
\footnotesize
\caption{WER (\%) $\downarrow$ on the multilingual track of the Open ASR Leaderboard, October 2026 version. The results of TranscribePsy-250M-EU-sub are the official results on the leaderboard (version 26-10-2026), and the results of TranscribePsy-250M-EU are our evaluation with the official leaderboard scripts (NeMo 2.7.2). The averages are computed as on the leaderboard: the language average is the mean over the test sets of each language, rounded to two decimals, and the overall average is the mean of the six language averages. -- marks test sets that are not in the leaderboard. Lower is better.}
\label{tab:oasr2026}
\begin{tabular}{l r r r r r r r r}
\toprule
& \multicolumn{4}{c}{TranscribePsy-250M-EU} & \multicolumn{4}{c}{TranscribePsy-250M-EU-sub} \\
\cmidrule(lr){2-5}\cmidrule(lr){6-9}
Language & FLEURS & MCV & MLS & Average & FLEURS & MCV & MLS & Average \\
\midrule
German & 7.40 & 8.22 & -- & 7.81 & 6.34 & 6.66 & -- & 6.50 \\
French & 9.76 & 9.63 & 4.82 & 8.07 & 8.15 & 8.27 & 4.07 & 6.83 \\
Italian & 4.32 & 6.61 & 7.07 & 6.00 & 3.70 & 5.37 & 6.36 & 5.14 \\
Spanish & 5.33 & 6.72 & 4.67 & 5.57 & 4.73 & 5.40 & 4.15 & 4.76 \\
Portuguese & 7.65 & -- & 11.03 & 9.34 & 7.24 & -- & 10.33 & 8.78 \\
Dutch & 9.08 & 9.41 & 5.74 & 8.08 & 9.11 & 7.11 & 5.02 & 7.08 \\
\midrule
\rowcolor{avgcol} Average (6 languages) & & & & 7.48 & & & & 6.52 \\
\bottomrule
\end{tabular}
\end{table}

\paragraph{Open ASR Leaderboard, October 2026 version.} The multilingual track of this version has 16 test sets in six languages and adds Dutch and MCV (CoVoST-2). On it, TranscribePsy-250M-EU has an average WER of 7.48 and TranscribePsy-250M-EU-sub 6.52 (Table~\ref{tab:oasr2026}). For TranscribePsy-250M-EU, we use the official scripts as of 9 October 2026. TranscribePsy-250M-EU-sub has the lower average on all six languages, by 0.56 points on Portuguese to 1.31 points on German. Some WERs differ slightly from those in Table~\ref{tab:wer} because the evaluation suite is different: Table~\ref{tab:oasr2026} uses the official leaderboard scripts, not our in-house pipeline.

\paragraph{Pareto frontier on the official leaderboard.} TranscribePsy-250M-EU-sub is listed on the official leaderboard from version 26-10-2026, and Figure~\ref{fig:oasr-pareto} shows the plot and the data from the official leaderboard page. On it, TranscribePsy-250M-EU-sub (6.52 WER, 0.25B parameters) is the smallest model on the Pareto frontier of WER and model size, followed by Parakeet-TDT-0.6B-v3 (5.20, 0.6B) and TheWhisper-large-v3-turbo (3.61, 0.8B). It replaces omniASR-CTC-300M v2 (14.88, 0.33B) as the smallest model on the frontier.

\paragraph{Inference cost.} On the GPU, TranscribePsy-250M-EU has an RTFx of 213 at batch size 1 and 2602 at batch size 32, with a peak memory of 2593~MB, 22\% less than the teacher. Among models of similar size, only omniASR-CTC-300M v2, a CTC model, is faster (848 and 3405), but it uses 5.7 times more memory. OWSM v4 small uses slightly less memory (2505~MB) but is 5.5 times slower.

\paragraph{Analysis.} Pruning and distillation keep most of the teacher's accuracy at about 40\% of its parameters. The gap that remains is mostly on English, and because it is largest on SPGISpeech, part of it likely comes from the data we leave out rather than from the smaller model.

\subsection{\texorpdfstring{Phone CPU: GGUF builds}{Phone CPU: GGUF builds}}
\label{sec:cpu}

\begin{table}[h]
\centering
\footnotesize
\caption{Systems in the phone CPU comparison. Model size is the file size in MB.}
\label{tab:systems}
\begin{tabular}{l l c r}
\toprule
\multicolumn{1}{c}{Model} & \multicolumn{1}{c}{Runtime} & Precision & Size (MB) $\downarrow$ \\
\midrule
\gc{TranscribePsy-250M-EU-sub-gguf} & \gc{qvac-fabric-speech.cpp} & \gc{Q8\_0} & \gc{305} \\
\gc{TranscribePsy-250M-EU-gguf} & \gc{qvac-fabric-speech.cpp} & \gc{Q8\_0} & \gc{307} \\
Parakeet-TDT-0.6B-v3 & qvac-fabric-speech.cpp & Q8\_0 & 750 \\
Whisper-small & whisper.cpp & Q8\_0 & 264 \\
Whisper-medium & whisper.cpp & Q8\_0 & 823 \\
omniASR-CTC-300M v2 & ONNX Runtime & INT8 & 366 \\
Qwen3-ASR-0.6B & llama.cpp + libmtmd & Q8\_0 & 854 \\
omniASR-CTC-1B v2 & CrispASR & Q8\_0 & 1056 \\
\bottomrule
\end{tabular}
\end{table}

We compare TranscribePsy-250M-EU-sub-gguf and TranscribePsy-250M-EU-gguf with six other 8-bit systems on all six phones with the 160 on-device utterances (Section~\ref{sec:evaldetails}). The long-form results on the Galaxy S26 Ultra are compared with those on the ANE in Section~\ref{sec:ane}.

\begin{figure}[h]
    \centering
    \includegraphics[width=\linewidth]{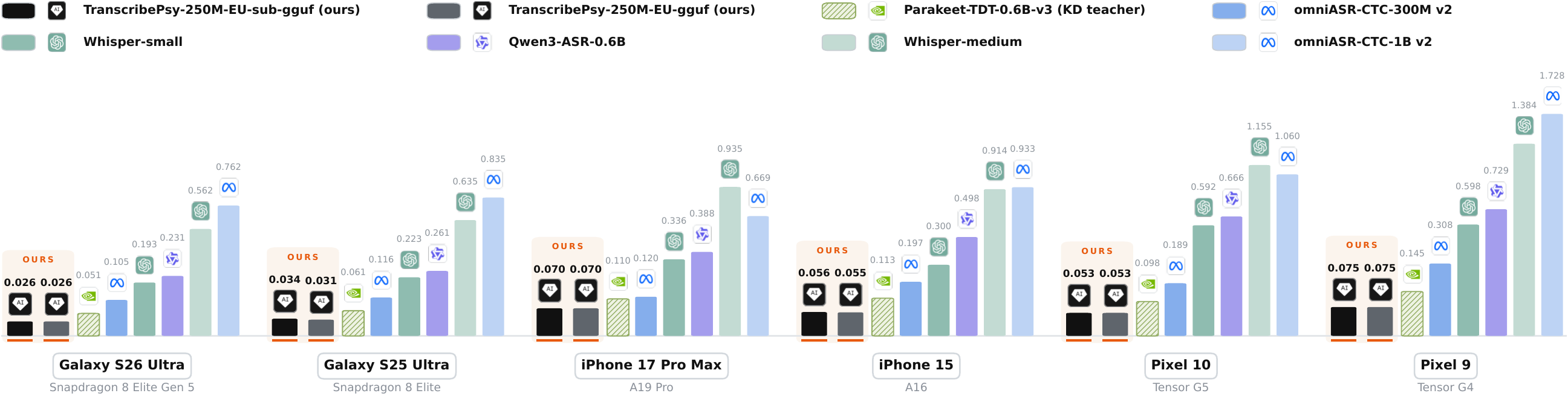}
    \caption{RTF of our GGUF builds and the baselines on the phone CPU of six phones, 160 MLS utterances. Lower is better.}
    \label{fig:cpurtf}
\end{figure}

\begin{table}[t]
\centering
\scriptsize
\caption{On-device efficiency of the GGUF builds and the baselines on the phone CPU, 160 MLS utterances. Mean $\pm$ standard deviation, best 3 out of 5 all kept. Lower is better. Latency is given with or without the cold start (see the notes below the table); -- marks values that are not measured. On each phone, bold marks the best and underline the second best in each column.}
\label{tab:cpu}
\begin{threeparttable}
\begin{tabular}{l r r r r r}
\toprule
& & \multicolumn{2}{c}{Latency (ms) $\downarrow$\tnote{a}} & & \\
\cmidrule(lr){3-4}
\multicolumn{1}{c}{Model} & \multicolumn{1}{c}{RTF $\downarrow$} & w/ cold start & w/o cold start & Cold start (ms) $\downarrow$ & Memory @10\,s (MiB) $\downarrow$ \\
\midrule
\multicolumn{6}{l}{\emph{Samsung Galaxy S26 Ultra (Snapdragon 8 Elite Gen 5)}} \\
\gc{TranscribePsy-250M-EU-sub-gguf} & \gc{\textbf{\pmstd{0.026}{0.000}}} & \gc{\textbf{\pmstd{633}{5}}} & \gc{--} & \gc{\textbf{\pmstd{213}{1}}} & \gc{\textbf{530}} \\
\gc{TranscribePsy-250M-EU-gguf} & \gc{\textbf{\pmstd{0.026}{0.000}}} & \gc{\underline{\pmstd{636}{4}}} & \gc{--} & \gc{\underline{\pmstd{217}{3}}} & \gc{\underline{533}} \\
Parakeet-TDT-0.6B-v3 & \underline{\pmstd{0.051}{0.002}} & \pmstd{1333}{47} & -- & \pmstd{523}{14} & 1014 \\
omniASR-CTC-300M v2 & \pmstd{0.105}{0.003} & -- & \pmstd{1603}{51}\tnote{b} & \pmstd{607}{72} & 844 \\
Whisper-small & \pmstd{0.193}{0.018} & \pmstd{3154}{272} & -- & \pmstd{254}{12} & 555 \\
Qwen3-ASR-0.6B & \pmstd{0.231}{0.003} & \pmstd{4192}{101} & -- & \pmstd{602}{77} & 1159 \\
Whisper-medium & \pmstd{0.562}{0.030} & \pmstd{9252}{484} & -- & \pmstd{843}{40} & 1464 \\
omniASR-CTC-1B v2 & \pmstd{0.762}{0.002} & \pmstd{11779}{25} & -- & \pmstd{407}{21} & 1277 \\
\midrule
\multicolumn{6}{l}{\emph{Samsung Galaxy S25 Ultra (Snapdragon 8 Elite)}} \\
\gc{TranscribePsy-250M-EU-sub-gguf} & \gc{\underline{\pmstd{0.034}{0.003}}} & \gc{\underline{\pmstd{771}{63}}} & \gc{--} & \gc{\underline{\pmstd{241}{19}}} & \gc{\textbf{533}} \\
\gc{TranscribePsy-250M-EU-gguf} & \gc{\textbf{\pmstd{0.031}{0.001}}} & \gc{\textbf{\pmstd{701}{10}}} & \gc{--} & \gc{\textbf{\pmstd{221}{2}}} & \gc{\underline{535}} \\
Parakeet-TDT-0.6B-v3 & \pmstd{0.061}{0.003} & \pmstd{1546}{74} & -- & \pmstd{594}{29} & 1017 \\
omniASR-CTC-300M v2 & \pmstd{0.116}{0.007} & -- & \pmstd{1768}{113}\tnote{b} & \pmstd{629}{6} & 841 \\
Whisper-small & \pmstd{0.223}{0.017} & \pmstd{3632}{280} & -- & \pmstd{284}{28} & 556 \\
Qwen3-ASR-0.6B & \pmstd{0.261}{0.011} & \pmstd{4643}{191} & -- & \pmstd{602}{29} & 1174 \\
Whisper-medium & \pmstd{0.635}{0.048} & \pmstd{10362}{783} & -- & \pmstd{846}{69} & 1487 \\
omniASR-CTC-1B v2 & \pmstd{0.835}{0.015} & \pmstd{12914}{241} & -- & \pmstd{397}{1} & 1278 \\
\midrule
\multicolumn{6}{l}{\emph{Google Pixel 10 (Tensor G5)}} \\
\gc{TranscribePsy-250M-EU-sub-gguf} & \gc{\textbf{\pmstd{0.053}{0.001}}} & \gc{\textbf{\pmstd{1240}{28}}} & \gc{--} & \gc{\textbf{\pmstd{327}{6}}} & \gc{\textbf{530}} \\
\gc{TranscribePsy-250M-EU-gguf} & \gc{\textbf{\pmstd{0.053}{0.000}}} & \gc{\underline{\pmstd{1243}{7}}} & \gc{--} & \gc{\textbf{\pmstd{327}{1}}} & \gc{\underline{532}} \\
Parakeet-TDT-0.6B-v3 & \underline{\pmstd{0.098}{0.012}} & \pmstd{2350}{244} & -- & \pmstd{709}{50} & 1013 \\
omniASR-CTC-300M v2 & \pmstd{0.189}{0.026} & -- & \pmstd{2871}{394}\tnote{b} & \pmstd{953}{48} & 848 \\
Whisper-small & \pmstd{0.592}{0.013} & \pmstd{9374}{188} & -- & \underline{\pmstd{339}{4}} & 554 \\
Qwen3-ASR-0.6B & \pmstd{0.666}{0.031} & \pmstd{11088}{473} & -- & \pmstd{759}{147} & 1160 \\
Whisper-medium & \pmstd{1.155}{0.048} & \pmstd{18391}{754} & -- & \pmstd{883}{23} & 1463 \\
omniASR-CTC-1B v2 & \pmstd{1.060}{0.092} & \pmstd{16450}{1405} & -- & \pmstd{1314}{32} & 1279 \\
\midrule
\multicolumn{6}{l}{\emph{Google Pixel 9 (Tensor G4)}} \\
\gc{TranscribePsy-250M-EU-sub-gguf} & \gc{\textbf{\pmstd{0.075}{0.004}}} & \gc{\underline{\pmstd{1570}{64}}} & \gc{--} & \gc{\underline{\pmstd{356}{5}}} & \gc{\textbf{530}} \\
\gc{TranscribePsy-250M-EU-gguf} & \gc{\textbf{\pmstd{0.075}{0.001}}} & \gc{\textbf{\pmstd{1552}{8}}} & \gc{--} & \gc{\textbf{\pmstd{338}{24}}} & \gc{\underline{532}} \\
Parakeet-TDT-0.6B-v3 & \underline{\pmstd{0.145}{0.002}} & \pmstd{3208}{115} & -- & \pmstd{860}{77} & 1013 \\
omniASR-CTC-300M v2 & \pmstd{0.308}{0.015} & -- & \pmstd{4708}{235}\tnote{b} & \pmstd{1036}{52} & 828 \\
Whisper-small & \pmstd{0.598}{0.019} & \pmstd{9478}{365} & -- & \pmstd{426}{70} & 554 \\
Qwen3-ASR-0.6B & \pmstd{0.729}{0.029} & \pmstd{12235}{475} & -- & \pmstd{754}{60} & 1161 \\
Whisper-medium & \pmstd{1.384}{0.065} & \pmstd{22163}{1076} & -- & \pmstd{1350}{111} & 1464 \\
omniASR-CTC-1B v2 & \pmstd{1.728}{0.121} & \pmstd{26608}{1883} & -- & \pmstd{1166}{58} & 1279 \\
\midrule
\multicolumn{6}{l}{\emph{iPhone 17 Pro Max (A19 Pro)}} \\
\gc{TranscribePsy-250M-EU-sub-gguf} & \gc{\textbf{\pmstd{0.070}{0.002}}} & \gc{--} & \gc{\textbf{\pmstd{1059}{23}}} & \gc{\underline{\pmstd{153}{10}}} & \gc{\textbf{542}} \\
\gc{TranscribePsy-250M-EU-gguf} & \gc{\textbf{\pmstd{0.070}{0.001}}} & \gc{--} & \gc{\underline{\pmstd{1065}{14}}} & \gc{\textbf{\pmstd{151}{6}}} & \gc{\underline{544}} \\
Parakeet-TDT-0.6B-v3 & \underline{\pmstd{0.110}{0.000}} & -- & \pmstd{1658}{6} & \pmstd{350}{10} & 1026 \\
omniASR-CTC-300M v2 & \pmstd{0.120}{0.001} & -- & \pmstd{1827}{24} & \pmstd{307}{13} & 859 \\
Whisper-small & \pmstd{0.336}{0.003} & -- & \pmstd{5032}{49} & \textbf{\pmstd{151}{11}} & 738 \\
Qwen3-ASR-0.6B & \pmstd{0.388}{0.020} & -- & \pmstd{5911}{300} & \pmstd{351}{10} & 1180 \\
Whisper-medium & \pmstd{0.935}{0.018} & -- & \pmstd{13994}{276} & \pmstd{402}{13} & 1770 \\
omniASR-CTC-1B v2 & \pmstd{0.669}{0.016} & -- & \pmstd{10177}{242} & \pmstd{525}{41} & 1279 \\
\midrule
\multicolumn{6}{l}{\emph{iPhone 15 (A16)}} \\
\gc{TranscribePsy-250M-EU-sub-gguf} & \gc{\underline{\pmstd{0.056}{0.004}}} & \gc{--} & \gc{\underline{\pmstd{854}{68}}} & \gc{\pmstd{221}{21}} & \gc{\textbf{537}} \\
\gc{TranscribePsy-250M-EU-gguf} & \gc{\textbf{\pmstd{0.055}{0.004}}} & \gc{--} & \gc{\textbf{\pmstd{846}{61}}} & \gc{\underline{\pmstd{218}{17}}} & \gc{\underline{540}} \\
Parakeet-TDT-0.6B-v3 & \pmstd{0.113}{0.032} & -- & \pmstd{1709}{474} & \pmstd{697}{77} & 1023 \\
omniASR-CTC-300M v2 & \pmstd{0.197}{0.029} & -- & \pmstd{3006}{431} & \pmstd{493}{136} & 832 \\
Whisper-small & \pmstd{0.300}{0.003} & -- & \pmstd{4456}{42} & \textbf{\pmstd{196}{6}} & 734 \\
Qwen3-ASR-0.6B & \pmstd{0.498}{0.003} & -- & \pmstd{7629}{52} & \pmstd{991}{168} & 1179 \\
Whisper-medium & \pmstd{0.914}{0.049} & -- & \pmstd{13652}{770} & \pmstd{896}{97} & 1766 \\
omniASR-CTC-1B v2 & \pmstd{0.933}{0.064} & -- & \pmstd{14303}{949} & \pmstd{1577}{60} & 1255 \\
\bottomrule
\end{tabular}
\begin{tablenotes}\scriptsize
\item[a] On Android, for every model except omniASR-CTC-300M v2 (note b), we start a new command-line process for each utterance, and the model is released when the process ends. Each utterance thus gives one cold-start measurement, and the mean over all utterances makes the cold-start value more accurate. A crash or leftover memory from one utterance also cannot affect the following ones. On the four Android phones, the latency of these models therefore includes the cold start; for the pure inference time, see the RTF. iOS does not allow an app to start other processes, so the process cannot be restarted for each utterance. The app loads the model once and reuses it, and the latency excludes model loading. 
\item[b] As an ONNX model, omniASR-CTC-300M v2 runs inside the app through ONNX Runtime on Android, so its latency excludes the cold start.

\end{tablenotes}
\end{threeparttable}
\end{table}

\paragraph{Results.} Table~\ref{tab:systems} lists the systems and Table~\ref{tab:cpu} gives the results on all six phones, and Figure~\ref{fig:cpurtf} shows the RTF. The two GGUF builds have a lower RTF, latency and memory than all six other systems on every phone. The RTF of TranscribePsy-250M-EU-sub-gguf ranges from 0.026 on the Galaxy S26 Ultra to 0.075 on the Pixel 9. The next-fastest models are Parakeet-TDT-0.6B-v3 and omniASR-CTC-300M v2. On the Galaxy S26 Ultra, the latency of Parakeet-TDT-0.6B-v3 is 2.1 times that of TranscribePsy-250M-EU-sub-gguf, and that of Whisper-small 5.0 times. omniASR-CTC-300M v2 has 2.5 times the latency of TranscribePsy-250M-EU-sub-gguf, although its latency excludes the cold start. The two GGUF builds also have the shortest cold start on all four Android phones. On the two iPhones, Whisper-small loads as fast or slightly faster. Memory at 10~s is 530 to 544~MiB for the two GGUF builds, against 554 to 738~MiB for Whisper-small, the next-lowest model.

\paragraph{Analysis.} The teacher gives the cleanest comparison, since it has the same architecture and runs in the same engine with the same Q8\_0 format. Against it, the two GGUF builds have a 1.6 to 2.1 times lower RTF and need about half the memory at 10~s. The speed-up is smaller than the 2.5 times reduction in parameters.

\subsection{Phone CPU: window length and overlap on long recordings}
\label{sec:window}

A long recording does not fit in a single encoder pass on a phone: the 583.25~s recording of Section~\ref{sec:evaldetails} was stopped by the Android low-memory killer on the Galaxy S26 Ultra.
The engine therefore encodes long input in windows~\citep{masmolla26_interspeech}, instead of one pass over a very long context~\citep{11365972}. The mel features are computed once for the whole recording. Each window has $W$ encoder frames (80~ms per frame) and $c$ frames of context on each side. The context frames are dropped after encoding, so consecutive windows overlap by $2c$ frames and each window keeps its central $W-2c$ frames. The kept frames are joined and decoded by the TDT decoder in one pass. We define the overlap as $2c/W$: 0\% places the windows back to back ($c=0$), 25\% uses $c=W/8$, and 50\% uses $c=W/4$. {In the earlier version of qvac-fabric-speech.cpp used for this study}, the first and last windows of a recording are shorter than the others, and the engine keeps one computation graph per input length. It frees the graph whenever the window length changes; otherwise, the graphs of three window lengths would stay in memory. The current version of qvac-fabric-speech.cpp uses windows of equal length and keeps only one computation graph at a time.

\paragraph{Setup.} We run TranscribePsy-250M-EU-sub-gguf on the CPU of the Galaxy S26 Ultra with 6 threads. We test window lengths of 15, 20, 30, 60, 90, 120 and 300~s (188 to 3750 encoder frames) and overlaps of 0, 25 and 50\%, 21 configurations in total. The test set has five English recordings from the long-form sets of the Open ASR Leaderboard~\citep{srivastav2025openasr}, 4872~s and 12,837 reference words in total: two conversational interviews from CORAAL~\citep{kendall2023coraal} (\texttt{ROC\_se0\_ag2\_m\_01\_4}, 583.25~s, and \texttt{DCA\_se3\_ag1\_f\_05\_1}, 1483.1~s), two earnings calls from Earnings-21 (1097.1~s) and Earnings-22 (874.73~s), and one talk from TED-LIUM (834.05~s). In each run, the five recordings are transcribed one after another, each in a new process. Table~\ref{tab:window} gives, for each configuration, the total number of windows, the RTF over all five recordings, the highest peak memory, the WER over all reference words and the WER of each recording.

\paragraph{Accuracy.} Without overlap, the WER falls steadily from 27.10 at 15~s to 13.98 at 120~s (Table~\ref{tab:window}), then rises again to 15.20 at 300~s. Short windows have many boundaries, and each boundary cuts the speech without context. A 25\% overlap gives each boundary context on both sides and lowers the WER at every window length, by 11.71 points at 15~s and 4.62 at 30~s, but only by 0.49 at 120~s and 0.60 at 300~s. Across the 35 pairs of recording and window length, it lowers the WER in 34 and never raises it. Going to 50\% overlap adds little: the WER over all recordings changes by $-0.70$ to $+0.32$ points, and on single recordings it rises in 15 of the 35 pairs. With overlap, windows of 20 to 120~s all give a WER between 12.44 and 13.64, while 15 and 300~s windows give 14.32 to 15.39. At every overlap, 300~s windows are worse than 120~s windows on four of the five recordings, most of all on the DCA interview. The boundaries hurt most on the two earnings calls, where a 25\% overlap at 15~s lowers the WER from 40.49 to 11.38 and from 40.90 to 22.35. The recordings differ more than the configurations do: with overlap, the WER ranges from 22.01 to 26.66 on the DCA interview but only from 3.23 to 3.76 on the TED talk.

\paragraph{Speed.} Relative to no overlap at the same window length, the RTF is 1.27 to 1.35 times higher at 25\% overlap and about 1.9 to 2.0 times higher at 50\%. These factors are close to $1/(1-\text{overlap})$, that is 1.33 and 2, the factor by which overlap increases the audio passed through the encoder. From 20~s upward, the RTF also grows with the window length, because the cost of self-attention per frame grows with the number of frames in the window. Without overlap, it rises from 0.0259 at 20~s to 0.0598 at 120~s and 0.1226 at 300~s. Windows of 15 and 20~s are within 4\% of each other at every overlap. Over all 21 configurations, the RTF ranges from 0.0249 to 0.2372.

\begin{table}[t]
\centering
\footnotesize
\caption{Window length and overlap on the Galaxy S26 Ultra CPU: TranscribePsy-250M-EU-sub-gguf on five long-form recordings (4872~s in total), single run per configuration. Windows is the total over the five recordings. RTF is the total compute time, excluding model loading, divided by the total audio duration, and RTFx is its inverse. Peak memory is the highest peak VmRSS over the five recordings. WER Overall is computed over all 12,837 reference words; the other WER columns give each recording (ROC and DCA: the two CORAAL interviews; Earn.: Earnings; TED: TED-LIUM). In the columns from RTF to WER Overall, the length of the blue bar is proportional to the value.}
\label{tab:window}
\setlength{\tabcolsep}{4pt}
\resizebox{\textwidth}{!}{%
\begin{tabular}{r r r r r r r@{\hspace{14pt}}r r r r r}
\toprule
& & & & & & \multicolumn{6}{c}{WER (\%) $\downarrow$} \\
\cmidrule(lr){7-12}
\makecell{Window\\(s)} & \makecell{Overlap\\(\%)} & Windows & RTF $\downarrow$ & RTFx $\uparrow$ & \makecell{Peak memory\\(MiB) $\downarrow$} & Overall & \makecell{ROC\\583\,s} & \makecell{DCA\\1483\,s} & \makecell{Earn.-21\\1097\,s} & \makecell{Earn.-22\\875\,s} & \makecell{TED\\834\,s} \\
\midrule
15 & 0 & 326 & \pbar{0.100}{0.0249} & \pbar{1.000}{40.2} & \pbar{0.100}{820} & \pbar{1.000}{27.10} & 13.51 & 28.32 & 40.49 & 40.90 & 8.78 \\
15 & 25 & 438 & \pbar{0.133}{0.0328} & \pbar{0.755}{30.4} & \pbar{0.100}{821} & \pbar{0.281}{15.39} & 7.79 & 24.29 & 11.38 & 22.35 & 3.76 \\
15 & 50 & 650 & \pbar{0.209}{0.0506} & \pbar{0.490}{19.8} & \pbar{0.100}{821} & \pbar{0.238}{14.69} & 8.57 & 23.72 & 13.03 & 15.61 & 3.55 \\
\midrule
20 & 0 & 246 & \pbar{0.104}{0.0259} & \pbar{0.963}{38.7} & \pbar{0.116}{924} & \pbar{0.679}{21.87} & 13.05 & 27.18 & 27.46 & 27.71 & 7.52 \\
20 & 25 & 326 & \pbar{0.139}{0.0340} & \pbar{0.730}{29.4} & \pbar{0.116}{924} & \pbar{0.174}{13.64} & 7.73 & 23.83 & 9.43 & 13.82 & 3.64 \\
20 & 50 & 485 & \pbar{0.207}{0.0502} & \pbar{0.492}{19.9} & \pbar{0.116}{924} & \pbar{0.153}{13.30} & 7.66 & 23.63 & 8.26 & 13.88 & 3.55 \\
\midrule
30 & 0 & 165 & \pbar{0.117}{0.0288} & \pbar{0.863}{34.7} & \pbar{0.147}{1129} & \pbar{0.433}{17.86} & 9.35 & 25.45 & 16.48 & 25.23 & 5.92 \\
30 & 25 & 218 & \pbar{0.159}{0.0388} & \pbar{0.640}{25.8} & \pbar{0.147}{1129} & \pbar{0.149}{13.24} & \textbf{7.60} & 23.17 & 9.62 & 12.79 & 3.35 \\
30 & 50 & 325 & \pbar{0.232}{0.0560} & \pbar{0.443}{17.9} & \pbar{0.147}{1129} & \pbar{0.141}{13.10} & \textbf{7.60} & 22.78 & 9.69 & 12.56 & 3.39 \\
\midrule
60 & 0 & 83 & \pbar{0.155}{0.0378} & \pbar{0.655}{26.4} & \pbar{0.242}{1749} & \pbar{0.282}{15.41} & 8.83 & 24.40 & 13.47 & 17.51 & 4.08 \\
60 & 25 & 110 & \pbar{0.211}{0.0511} & \pbar{0.485}{19.6} & \pbar{0.242}{1750} & \pbar{0.121}{12.79} & 7.86 & 22.81 & 7.97 & 12.67 & 3.39 \\
60 & 50 & 165 & \pbar{0.320}{0.0769} & \pbar{0.320}{13.0} & \pbar{0.242}{1749} & \pbar{0.100}{\textbf{12.44}} & 7.86 & \textbf{22.01} & 8.00 & \textbf{11.81} & 3.55 \\
\midrule
90 & 0 & 57 & \pbar{0.205}{0.0497} & \pbar{0.498}{20.1} & \pbar{0.337}{2370} & \pbar{0.213}{14.28} & 8.31 & 24.86 & 10.68 & 13.65 & 3.55 \\
90 & 25 & 74 & \pbar{0.268}{0.0646} & \pbar{0.383}{15.5} & \pbar{0.337}{2370} & \pbar{0.132}{12.96} & 8.25 & 23.22 & 8.26 & 12.33 & \textbf{3.23} \\
90 & 50 & 110 & \pbar{0.398}{0.0952} & \pbar{0.258}{10.5} & \pbar{0.337}{2369} & \pbar{0.152}{13.28} & 7.99 & 23.51 & 8.22 & 13.82 & 3.51 \\
\midrule
120 & 0 & 43 & \pbar{0.248}{0.0598} & \pbar{0.412}{16.7} & \pbar{0.432}{2990} & \pbar{0.195}{13.98} & 7.92 & 24.86 & 9.29 & 14.00 & 3.51 \\
120 & 25 & 57 & \pbar{0.323}{0.0775} & \pbar{0.318}{12.9} & \pbar{0.432}{2990} & \pbar{0.164}{13.49} & 7.92 & 24.33 & 8.08 & 13.82 & 3.35 \\
120 & 50 & 83 & \pbar{0.486}{0.1160} & \pbar{0.210}{8.6} & \pbar{0.432}{2993} & \pbar{0.148}{13.23} & 8.05 & 23.69 & 8.15 & 12.96 & 3.59 \\
\midrule
300 & 0 & 17 & \pbar{0.514}{0.1226} & \pbar{0.200}{8.2} & \pbar{1.000}{6702} & \pbar{0.269}{15.20} & 8.77 & 26.70 & 9.29 & 16.01 & 4.62 \\
300 & 25 & 23 & \pbar{0.657}{0.1563} & \pbar{0.155}{6.4} & \pbar{0.997}{6683} & \pbar{0.233}{14.60} & 8.12 & 26.66 & \textbf{7.89} & 15.96 & 3.59 \\
300 & 50 & 34 & \pbar{1.000}{0.2372} & \pbar{0.100}{4.2} & \pbar{1.000}{6700} & \pbar{0.215}{14.32} & 8.31 & 26.57 & \textbf{7.89} & 13.82 & 3.68 \\
\bottomrule
\end{tabular}}
\end{table}

\paragraph{Memory.} The peak memory depends on the window length but hardly on the overlap: at each window length, the three overlaps differ by at most 3~MiB up to 120~s and by 19~MiB at 300~s. It grows from 820~MiB at 15~s to 2993~MiB at 120~s and 6702~MiB at 300~s, about 21~MiB per second of window. It also grows slowly with the length of the recording, because the waveform, the mel features and the encoder output of the whole recording stay in memory: at 30~s without overlap, it is 1002~MiB on the 583.25~s recording and 1129~MiB on the 1483.1~s recording, about 8~MiB per minute of audio. No run was stopped by the low-memory killer.

\paragraph{Measurement notes.} Each configuration is a single run, on one of several Galaxy S26 Ultra devices. The transcripts are deterministic, so the WER does not depend on the run. The RTF is less stable, because the device heats up as the five recordings are transcribed in a fixed order. In the 120~s, 50\% configuration, the RTF of the last three recordings was 19 to 22\% higher than that of the first. This study covers the CPU only; on the ANE, the segment length is fixed by the exported encoder (Section~\ref{sec:coreml}).

\paragraph{Analysis.} To lower the WER, overlap is cheaper than a longer window. At 30~s, a 25\% overlap lowers the WER by 4.62 points with no extra memory, while going from 30 to 120~s without overlap lowers it by 3.88 points and costs 1861~MiB more. Beyond 120~s, longer windows only add time and memory. We therefore recommend 60~s windows with 25\% overlap: the WER is 12.79, 0.35 points above the best configuration, at an RTF of 0.051 and 1750~MiB of peak memory. On phones with less memory, 30~s windows with 25\% overlap need 1129~MiB and give a WER of 13.24 at an RTF of 0.039. For Table~\ref{tab:longcpu}, we instead use 15~s windows without overlap, the segment length of Voz and of TranscribePsy-250M-EU-sub-coreml, so that the CPU and the ANE are compared {with the same maximum segment length of 15~s}.

\subsection{\texorpdfstring{Apple Neural Engine: Core ML builds}{Apple Neural Engine: Core ML builds}}
\label{sec:ane}

We compare TranscribePsy-250M-EU-sub-coreml with Voz on the iPhone 17 Pro Max and the iPhone 15, on the 160 on-device utterances and on the long-form recordings (Section~\ref{sec:evaldetails}). The app loads the model once and then transcribes all utterances, so latency excludes model loading.

\begin{table}[h]
\centering
\footnotesize
\caption{Utterance-level transcription on the ANE: the same 160 MLS utterances as in Section~\ref{sec:cpu}. Mean $\pm$ standard deviation, best 3 out of 5 all kept. Lower is better.}
\vspace{-1mm}
\label{tab:ane}
\setlength{\tabcolsep}{5pt}
\begin{threeparttable}
\begin{tabular}{l r r r r}
\toprule
& \multicolumn{2}{c}{iPhone 17 Pro Max} & \multicolumn{2}{c}{iPhone 15} \\
\cmidrule(lr){2-3}\cmidrule(lr){4-5}
& \gc{\makecell{TranscribePsy-250M-\\EU-sub-coreml}} & \multicolumn{1}{c}{Voz} & \gc{\makecell{TranscribePsy-250M-\\EU-sub-coreml}} & \multicolumn{1}{c}{Voz} \\
\midrule
RTF $\downarrow$ & \gc{\textbf{\pmstd{0.01366}{0.00012}}} & \pmstd{0.01664}{0.00026} & \gc{\textbf{\pmstd{0.01757}{0.00019}}} & \pmstd{0.02338}{0.00004} \\
Latency (ms) $\downarrow$ & \gc{\textbf{\pmstd{207.3}{1.8}}} & \pmstd{253.4}{4.0} & \gc{\textbf{\pmstd{266.6}{2.8}}} & \pmstd{354.8}{0.6} \\
Cold start (s) $\downarrow$ & \gc{\textbf{\pmstd{12.42}{0.34}}} & \pmstd{18.64}{0.78} & \gc{\textbf{\pmstd{14.27}{1.39}}} & \pmstd{22.49}{0.83} \\
Peak memory @10\,s (MiB)\tnote{a} $\downarrow$ & \gc{\textbf{262.7}} & 502.9 & \gc{\textbf{249.5}} & 497.3 \\
Model size (MB) $\downarrow$ & \gc{\textbf{212}} & 488.8 & \gc{\textbf{212}} & 488.8 \\
\bottomrule
\end{tabular}
\begin{tablenotes}\footnotesize
\item[a] Includes both the peak footprint and the memory occupied by the Core ML model.
\end{tablenotes}
\end{threeparttable}
\end{table}

\paragraph{Utterance-level results.} On the 160 utterances (Table~\ref{tab:ane}), our build has an RTF 1.22 times lower than Voz on the iPhone 17 Pro Max and 1.33 times lower on the iPhone 15. Cold start is 1.5 to 1.6 times shorter, and the model is 2.3 times smaller.
The lead is smaller on single utterances than on long recordings, as the batched decoder decodes only one segment per call instead of 16, while a long recording fills all 16.

\begin{table}[h]
\centering
\footnotesize
\caption{Long-form transcription on the ANE: CORAAL recording \texttt{ROC\_se0\_ag2\_m\_01\_4} (583.25~s). Mean $\pm$ standard deviation, best 3 out of 5 all kept. Lower is better.}
\vspace{-1mm}
\label{tab:anelong}
\begin{threeparttable}
\begin{tabular}{l r r r r}
\toprule
& \multicolumn{2}{c}{iPhone 17 Pro Max} & \multicolumn{2}{c}{iPhone 15} \\
\cmidrule(lr){2-3}\cmidrule(lr){4-5}
& \gc{\makecell{TranscribePsy-250M-\\EU-sub-coreml}} & \multicolumn{1}{c}{Voz} & \gc{\makecell{TranscribePsy-250M-\\EU-sub-coreml}} & \multicolumn{1}{c}{Voz} \\
\midrule
RTF ($\times 10^{-3}$) $\downarrow$ & \gc{\textbf{\pmstd{2.75}{0.07}}} & \pmstd{3.91}{0.10} & \gc{\textbf{\pmstd{3.17}{0.02}}} & \pmstd{4.68}{0.26} \\
Latency (ms) $\downarrow$ & \gc{\textbf{\pmstd{1606.8}{42.0}}} & \pmstd{2279.2}{61.0} & \gc{\textbf{\pmstd{1851.6}{12.7}}} & \pmstd{2732.2}{153.0} \\
Cold start (s) $\downarrow$ & \gc{\textbf{\pmstd{12.70}{0.43}}} & \pmstd{18.42}{0.60} & \gc{\textbf{\pmstd{13.87}{0.35}}} & \pmstd{22.16}{1.24} \\
Peak memory (MiB)\tnote{a} $\downarrow$ & \gc{\textbf{333.4}} & 569.9 & \gc{\textbf{319.9}} & 606.6 \\
Model size (MB) $\downarrow$ & \gc{\textbf{212}} & 488.8 & \gc{\textbf{212}} & 488.8 \\
\bottomrule
\end{tabular}
\begin{tablenotes}\footnotesize
\item[a] Includes both the peak footprint and the memory occupied by the Core ML model.
\end{tablenotes}
\end{threeparttable}
\end{table}

\paragraph{Long-form results.} On the 583.25~s recording (Table~\ref{tab:anelong}), our build has an RTF 1.42 times lower than Voz on the iPhone 17 Pro Max and {1.48} times lower on the iPhone 15, and a 1.45 and 1.60 times shorter cold start. Its peak memory is 333.4 and 319.9~MiB, against 569.9 and 606.6~MiB for Voz.

\begin{table}[h]
\centering
\footnotesize
\caption{Long-form transcription on the phone CPU and the ANE: CORAAL recording \texttt{ROC\_se0\_ag2\_m\_01\_4} (583.25~s). Mean $\pm$ standard deviation, best 3 out of 5 all kept. Lower is better.}
\label{tab:longcpu}
\begin{tabular}{l r}
\toprule
Model & \multicolumn{1}{c}{RTF $\downarrow$} \\
\midrule
\multicolumn{2}{l}{\emph{Samsung Galaxy S26 Ultra, CPU}} \\
\gc{TranscribePsy-250M-EU-sub-gguf} & \gc{\textbf{\pmstd{0.0247}{0.0002}}} \\
omniASR-CTC-300M v2 & \pmstd{0.0793}{0.0005} \\
Whisper-small & \pmstd{0.0901}{0.0005} \\
\midrule
\multicolumn{2}{l}{\emph{iPhone 17 Pro Max, ANE}} \\
\gc{TranscribePsy-250M-EU-sub-coreml} & \gc{\textbf{\pmstd{0.00275}{0.00007}}} \\
\multicolumn{1}{l}{Voz} & \pmstd{0.00391}{0.00010} \\
\bottomrule
\end{tabular}
\end{table}

\paragraph{Long-form audio on the CPU and the ANE.} Table~\ref{tab:longcpu} gives the RTF on the same 583.25~s recording on the CPU of the Galaxy S26 Ultra and on the ANE of the iPhone 17 Pro Max. First, on the Galaxy S26 Ultra, all three models are faster on this recording than on the 160 utterances (Table~\ref{tab:cpu}): the RTF is 0.0247 against 0.026 for TranscribePsy-250M-EU-sub-gguf, 0.0793 against 0.105 for omniASR-CTC-300M v2, and 0.0901 against 0.193 for Whisper-small. This is consistent with the ANE, where the RTF of our build is 0.00275 on this recording against 0.01366 on the 160 utterances (Tables~\ref{tab:ane} and~\ref{tab:anelong}). Second, the order of the models does not change: TranscribePsy-250M-EU-sub-gguf is the fastest of the three on both the single utterances and the long recording, with an RTF 3.2 times lower than omniASR-CTC-300M v2 and 3.7 times lower than Whisper-small on this recording. Third, the ANE is much faster than the CPU: TranscribePsy-250M-EU-sub-coreml on the iPhone 17 Pro Max has an RTF about 9 times lower than TranscribePsy-250M-EU-sub-gguf on the Galaxy S26 Ultra. Its cold start, however, is much longer: 12.70~s against 213~ms (Tables~\ref{tab:anelong} and~\ref{tab:cpu}).

\begin{table}[!htbp]
\centering
\footnotesize
\begin{minipage}[t]{0.53\textwidth}
\centering
\caption{Long-form transcription on the ANE: TED-LIUM talk \texttt{MichaelSpecter} (921.06~s) on the iPhone 17 Pro Max, single run. Lower is better.}
\label{tab:anelongted}
\begin{threeparttable}
\begin{tabular}{l r r}
\toprule
& \gc{\makecell{TranscribePsy-250M-\\EU-sub-coreml}} & \multicolumn{1}{c}{Voz} \\
\midrule
RTF ($\times 10^{-3}$) $\downarrow$ & \gc{\textbf{2.58}} & 3.62 \\
Latency (ms) $\downarrow$ & \gc{\textbf{2373.5}} & 3335.0 \\
Cold start (s) $\downarrow$ & \gc{\textbf{12.14}} & 17.49 \\
Peak memory (MiB)\tnote{a} $\downarrow$ & \gc{\textbf{374.4}} & 635.1 \\
Model size (MB) $\downarrow$ & \gc{\textbf{212}} & 488.8 \\
\bottomrule
\end{tabular}
\begin{tablenotes}\footnotesize
\item[a] Includes both the peak footprint and the memory occupied by the Core ML model.
\end{tablenotes}
\end{threeparttable}
\end{minipage}\hfill
\begin{minipage}[t]{0.43\textwidth}
\centering
\caption{Time of the three stages of our build on the same talk (Table~\ref{tab:anelongted}) and their share of the latency.}
\label{tab:anestages}
\begin{threeparttable}
\begin{tabular}{l r r}
\toprule
Stage & Time (ms) & Share (\%) \\
\midrule
Mel front-end (CPU) & 411.0 & 17.3 \\
Encoder (ANE) & 1296.1 & 54.6 \\
Decoder (ANE) & 664.4 & 28.0 \\
Latency\tnote{a} & 2373.5 & 100.0 \\
\bottomrule
\end{tabular}
\begin{tablenotes}\footnotesize
\item[a] Also includes 1.8~ms (0.1\%) for splitting the audio into segments and joining the transcripts.
\end{tablenotes}
\end{threeparttable}
\end{minipage}
\end{table}

\paragraph{Long-form results on a TED talk.} On the 921.06~s TED-LIUM talk (Table~\ref{tab:anelongted}), our build has an RTF 1.41 times lower than Voz, a 1.44 times shorter cold start and a 1.70 times lower peak memory, 374.4 against 635.1~MiB. The encoder on the ANE takes 54.6\% of the latency, the decoder 28.0\% and the mel front-end on the CPU 17.3\% (Table~\ref{tab:anestages}). Compared with Table~\ref{tab:anelong}, both models are faster on this recording: the RTF is 6.2\% lower for our build and 7.4\% lower for Voz, a similar gain.

\begin{table}[!htbp]
\centering
\footnotesize
\caption{Effect of each step on the ANE, on the same 583.25~s recording on the iPhone 17 Pro Max. Step 3 is the released build (Table~\ref{tab:anelong}). Lower is better.}
\label{tab:anesteps}
\begin{threeparttable}
\begin{tabular}{l c c c}
\toprule
& Step 1\tnote{a} & Step 2\tnote{a} & \gc{Step 3} \\
\midrule
Encoder & ANE & ANE & \gc{ANE} \\
Decoder & CPU & ANE & \gc{ANE} \\
Mel front-end & CPU & CPU & \gc{CPU, STFT in blocks} \\
\midrule
RTF ($\times 10^{-3}$) $\downarrow$ & 3.59 & 2.74 & \gc{\pmstd{2.75}{0.07}} \\
Latency (ms) $\downarrow$ & 2094.1 & 1600.6 & \gc{\pmstd{1606.8}{42.0}} \\
Cold start (s) $\downarrow$ & --\tnote{c} & 12.64 & \gc{\pmstd{12.70}{0.43}} \\
Peak memory (MiB)\tnote{b} $\downarrow$ & --\tnote{c} & 453.8 & \gc{\textbf{333.4}} \\
\quad of which measured footprint $\downarrow$ & --\tnote{c} & 267.8 & \gc{\textbf{\pmstd{147.4}{0.1}}} \\
\bottomrule
\end{tabular}
\begin{tablenotes}\footnotesize
\item[a] Single run.
\item[b] Includes both the peak footprint and the memory occupied by the model.
\item[c] In step 1 the encoder weights are also loaded on the CPU side, so its cold start and memory are not comparable and are not shown.
\end{tablenotes}
\end{threeparttable}
\end{table}

\paragraph{Ablation study.} Table~\ref{tab:anesteps} tests two choices of our build: which parts run on the ANE, and whether the mel front-end computes the STFT in blocks. With only the encoder on the ANE, the RTF is $3.59\times10^{-3}$. Running the decoder on the ANE as well, with the batched decoder of Section~\ref{sec:coreml}, lowers it to $2.74\times10^{-3}$, 1.31 times lower. Computing the STFT in blocks (Section~\ref{sec:deploy}) leaves the RTF unchanged and lowers the measured footprint from 267.8 to 147.4~MiB, and the peak memory from 453.8 to 333.4~MiB. We keep the mel front-end on the CPU. The ANE has no FFT, so the transform would have to run as a convolution, and in fp16 the floor of the logarithm could not stay at $2^{-24}$, so the features may no longer match the fp32 features used in training. On a list of utterances, the CPU computes the mel features of the next utterance while the ANE processes the current one (Figure~\ref{fig:anepipe}).

\paragraph{Segment length.} Segments of 20~s need a Core ML encoder exported with a fixed input of 2000 mel frames, which makes the encoder 3.8~MB larger (191.24 against 187.43~MB, Table~\ref{tab:aneseg}). On the 583.25~s recording, they lower the RTF by 4.7\%, from $2.75\times10^{-3}$ to $2.62\times10^{-3}$, and the latency from 1606.8 to 1530.6~ms. They raise the peak memory by 3.6~MiB because of the larger encoder file, and leave the cold start unchanged. The two settings are therefore close, and the released build uses 15~s segments, the same window as Voz.

\paragraph{TranscribePsy-250M-EU-coreml.} In GGUF, the engine builds the computation graph at run time, so the CAFE routing only adds or skips the adapters. Core ML instead compiles static programs with fixed input shapes, and the ANE cannot run control flow that depends on the data. TranscribePsy-250M-EU-coreml therefore packages its encoder as one multifunction Core ML model with three functions that share one set of 6-bit weights at a fixed input of 2001 mel frames: \texttt{en}, \texttt{other} with the CAFE adapters, and \texttt{gate} over the first 12 layers. Its decoder is in FP16. By default, the gate reads the first 20~s of a recording and chooses one route for the whole recording. TranscribePsy-250M-EU-sub-coreml is a single-route export with no adapters or gate, a fixed input of 1500 mel frames, and a 6-bit decoder. Because of this difference, qvac-fabric-speech.cpp runs the two builds with different engine designs. On the 583.25~s recording in Table~\ref{tab:aneseg}, the five runs of TranscribePsy-250M-EU-coreml give the same transcript. 
Against TranscribePsy-250M-EU-sub-coreml with 20~s segments, its RTF is $2.48\times10^{-3}$ against $2.62\times10^{-3}$ and its peak memory about 358 against 337.0~MiB. {An RTF of $2.48\times10^{-3}$ means that TranscribePsy-250M-EU-coreml runs 403 times faster than real time.} 
Its cold start is 33.45 against 12.73~s, because on first load the ANE compiles each of its three encoder functions separately. These differences therefore come from both the models and the engine designs, and cannot be separated.

\begin{table}[!htbp]
\centering
\footnotesize
\caption{Segment length and TranscribePsy-250M-EU-coreml on the ANE: the same 583.25~s recording on the iPhone 17 Pro Max. Left: results, mean $\pm$ standard deviation, best 3 out of 5 all kept. Right: size (MB) and precision of each part of the package, with the encoder and the decoder in Core ML. The released TranscribePsy-250M-EU-sub-coreml uses 15~s segments (Table~\ref{tab:anelong}). Because the two models differ in structure, qvac-fabric-speech.cpp runs them with different engine designs, so the comparison includes both the model and the engine differences. Lower is better.}
\label{tab:aneseg}
\footnotesize
\setlength{\tabcolsep}{3.5pt}
\resizebox{\linewidth}{!}{%
\begin{tabular}[t]{l r r r}
\toprule
& \multicolumn{2}{c}{\makecell{TranscribePsy-250M-\\EU-sub-coreml}} & \multicolumn{1}{c}{\makecell{TranscribePsy-250M-\\EU-coreml}} \\
\cmidrule(lr){2-3}\cmidrule(lr){4-4}
& \gc{\makecell{15\,s\\(released)}} & \multicolumn{1}{c}{20\,s} & \multicolumn{1}{c}{20\,s} \\
\midrule
RTF ($\times 10^{-3}$) $\downarrow$ & \gc{\pmstd{2.75}{0.07}} & \pmstd{2.62}{0.02} & \pmstd{2.48}{0.06} \\
Latency (ms) $\downarrow$ & \gc{\pmstd{1606.8}{42.0}} & \pmstd{1530.6}{13.9} & \pmstd{1448.2}{33.8} \\
Cold start (s) $\downarrow$ & \gc{\pmstd{12.70}{0.43}} & \pmstd{12.73}{0.53} & \pmstd{33.45}{1.13} \\
Peak memory (MiB)$^{a}$ $\downarrow$ & \gc{333.4} & 337.0 & 358 \\
\quad measured footprint $\downarrow$ & \gc{\pmstd{147.4}{0.1}} & \pmstd{147.4}{0.1} & \pmstd{155.9}{0.2} \\
\quad Core ML model files $\downarrow$ & \gc{186.0} & 189.6 & 202.0 \\
\bottomrule
\end{tabular}\hspace{12pt}%
\begin{tabular}[t]{l r r r}
\toprule
& \multicolumn{2}{c}{\makecell{TranscribePsy-250M-\\EU-sub-coreml}} & \multicolumn{1}{c}{\makecell{TranscribePsy-250M-\\EU-coreml}} \\
\cmidrule(lr){2-3}\cmidrule(lr){4-4}
Size (MB) & \gc{\makecell{15\,s\\(released)}} & \multicolumn{1}{c}{20\,s} & \multicolumn{1}{c}{20\,s} \\
\midrule
Encoder & \gc{187.43 (6-bit)} & 191.24 (6-bit) & 193.06 (6-bit) \\
Decoder & \gc{7.62 (6-bit)} & 7.62 (6-bit) & 18.72 (FP16) \\
GGUF & \gc{17.31 (Q8\_0)} & 17.31 (Q8\_0) & 19.84 (Q8\_0) \\
\midrule
Total $\downarrow$ & \gc{212.37} & 216.17 & 231.62 \\
\bottomrule
\end{tabular}}
\par\vspace{3pt}
{\raggedright $^{a}$\,The sum of the measured footprint and the Core ML model files.\par}
\end{table}

\paragraph{Analysis.} Which on-device build to use depends on how an app uses the model. On the same 160 utterances and iPhones, TranscribePsy-250M-EU-sub-coreml has a 5.1 and 3.2 times lower RTF than TranscribePsy-250M-EU-sub-gguf on the CPU (Tables~\ref{tab:cpu} and~\ref{tab:ane}), but it takes 12 to 14~s to load, against 153 and 221~ms. A GGUF build is the better choice for an app that loads the model for a single request, and a Core ML build for an app that keeps it loaded. The utterance-level test stands for everyday use with single utterances, and the long-form tests for recordings such as meetings and lectures.

\section{Limitations}
\label{sec:limits}

\begin{itemize}[leftmargin=*]
\item \textbf{Languages.} TranscribePsy-250M-EU and its on-device builds support 25 European languages, and TranscribePsy-250M-EU-sub and its on-device builds support eight. Other languages are not supported.
\item \textbf{English.} The models remain behind the teacher on English short-form, most clearly on SPGISpeech, because we leave out some datasets to avoid commercial-use and redistribution risks.
\item \textbf{Streaming.} The models transcribe complete utterances, {and their architecture does not directly support streaming}, such as chunk-wise transducers~\citep{11460802}.

\end{itemize}

\section{Conclusion}
\label{sec:conclusion}

We present TranscribePsy-250M, a family of six compact multilingual ASR models for on-device use: two 254M-parameter checkpoints, initialized by structured pruning of Parakeet-TDT-0.6B-v3 and trained by knowledge distillation on 564k hours of speech, with CAFE for the 25-language model, each with a GGUF build and a Core ML build. TranscribePsy-250M has the lowest WER among open models of similar size {that we evaluate} on the Open ASR Leaderboard, MLS and Common Voice v25, and on MLS it is also ahead of models three to six times larger. On phones, the GGUF builds are faster and use less memory than six other systems on the CPU of six devices, and on the Apple Neural Engine the Core ML build of TranscribePsy-250M-EU-sub is faster, loads faster and is less than half the size of Voz, the state-of-the-art Core ML build of the teacher. On long recordings on the CPU, a window overlap of 25\% removes most of the accuracy loss at window boundaries. All six models are released under the Apache 2.0 license. 

\bibliographystyle{unsrtnat}
\bibliography{bibliography}

\end{document}